\documentclass[10pt]{article} % For LaTeX2e
\usepackage[preprint]{tmlr}

\usepackage{amsmath,amsfonts,bm}

\def\eqref#1{equation~\ref{#1}}
\def\1{\bm{1}}

\DeclareMathAlphabet{\mathsfit}{\encodingdefault}{\sfdefault}{m}{sl}
\SetMathAlphabet{\mathsfit}{bold}{\encodingdefault}{\sfdefault}{bx}{n}

\usepackage{hyperref}
\usepackage{graphicx}
\usepackage{booktabs}
\usepackage{url}
\usepackage{tabularx}
\usepackage[T1]{fontenc}
\usepackage{amssymb}
\usepackage{caption}
\usepackage{pifont}
\usepackage{framed}
\newcommand{\prompton}{\ding{51}}   % ✓
\newcommand{\promptoff}{\ding{55}}  % ✗

\usepackage{changepage}
\usepackage{multirow}
\usepackage{makecell}
\usepackage[normalem]{ulem}
\usepackage[table]{xcolor}
\usepackage{xspace}
\usepackage{wrapfig}

\newcommand{\gptSixAstra}{GPT-6-Astra\xspace}
\newcommand{\gptSixOneSol}{GPT-6.1-Sol\xspace}
\newcommand{\gptSixOneTerra}{GPT-6.1-Terra\xspace}
\newcommand{\gptSixTwoAstra}{GPT-6.2-Astra\xspace}
\newcommand{\gptSixTwoSol}{GPT-6.2-Sol\xspace}
\newcommand{\fableFiveTwo}{Claude~Fable~5.2\xspace}

\title{Frontier Models are Strong Closed-Loop Drivers}
\author{\name Liangyu Zhong \\
      \addr Institute of Mathematics, Technical University of Berlin\\
      CARIAD SE, Volkswagen Group
      \AND
      \name Joachim Sicking \\
      \addr CARIAD SE, Volkswagen Group
      \AND
      \name Yi Wang\\
      \addr Institute for Artificial Intelligence, University of Stuttgart
      \AND
      \name Fabian Hueger \\
      \addr  CARIAD SE, Volkswagen Group
      \AND
    \name Hanno Gottschalk \\
    \addr Institute of Mathematics, Technical University of Berlin
      }

\def\month{MM}  % Insert correct month for camera-ready version
\def\year{YYYY} % Insert correct year for camera-ready version
\def\openreview{\url{https://openreview.net/forum?id=XXXX}} % Insert correct link to OpenReview for camera-ready version

\begin{document}

\maketitle

\begin{abstract}
Recent advances in frontier vision-language models (VLMs) have
demonstrated their potential for embodied decision-making, yet
their capabilities in closed-loop driving remain
largely unexplored. In this work, we systematically evaluate
frontier generalist VLMs such as \gptSixTwoAstra and \fableFiveTwo as standalone driving agents without
driving-specific fine-tuning or architectural modifications.
Using a natural-language interface that translates visual
observations and navigation instructions into target speeds
and geometric paths, we evaluate these models on Bench2Drive
and Fail2Drive in the CARLA simulator.
Our results show that frontier generalist VLMs achieve
closed-loop driving performance comparable to the specialist
model SimLingo, while demonstrating substantially stronger
generalization to novel driving scenarios.
We further demonstrate that a representative
generalist VLM maintains strong driving
performance across changes in scene representation,
camera configuration, and image modality,
under which SimLingo suffers substantial
performance degradation.
A detailed analysis of GPT-6.2-Sol reveals significantly
stronger collision avoidance than SimLingo, with counterfactual
rollouts attributing this advantage primarily to longitudinal
decision-making. However, GPT-6.2-Sol frequently fails to
complete routes due to prolonged waiting around obstacles
and junctions.
We show that explicit driving instructions and actor-aware reasoning can mitigate these failures,
with improvements observed across GPT and Claude models
without additional training.
Together, our findings establish frontier generalist VLMs
as competitive closed-loop driving agents and highlight
their potential for robust, adaptable driving through
\mbox{natural-language interaction}.
\end{abstract}

%%%%%%%%%%%%%%%%%%%%%%%%%%%%%%%%%%%%%%%%%%%%%%%%%%%%%%%%%%%%%%%%%%%%%%%%%%%
\section{Introduction}\label{sec:intro}
% \TODO{RUA: robot-use-agent}
Automated driving research increasingly supplements open-loop benchmarks~\citep{nuscenes,wode2e} with closed-loop evaluation~\citep{b2d,hugsim,alpasim}, since a policy that predicts recorded trajectories accurately may still drive poorly. \textit{Open-loop} evaluation compares predicted trajectories with ground truth on fixed, recorded observations, so the policy's outputs never affect what it sees next. In \textit{closed-loop} evaluation, by contrast, each action shapes the vehicle states and observations that follow. The policy must therefore cope with compounding errors and out-of-distribution states of its own making~\citep{dagger}, which open-loop evaluation cannot reveal.
Recent Vision-Language-Action (VLA) models~\citep{simlingo,orion}
have achieved strong performance on closed-loop driving benchmarks.
Many of these approaches build upon pretrained vision-language
models (VLMs) by adapting them to predict driving-specific
actions. We refer to these models as \textit{specialist vision-language models}.  However, strong closed-loop driving performance in existing
approaches often depends on driving-specific architectural
adaptations, such as specialized trajectory prediction heads~\citep{simlingo, alpamayo},
and extensive fine-tuning on driving datasets~\citep{drivelm,pdm_lite}. These approaches require substantial effort in model
architecture design, driving-specific data collection,
and fine-tuning, which may also compromise the
general-purpose capabilities acquired during
pretraining~\citep{forgetting}.

Recent studies have demonstrated that frontier VLMs,
including OpenAI and Anthropic models, can perform robotic
manipulation tasks without task-specific architectural
modifications or parameter fine-tuning~\citep{unexpected_policy,
show_harness,su2026astra}. We refer to these models as \textit{generalist vision-language models}.
However, success in robotic manipulation does not necessarily
translate to automated driving, as the two domains impose
different requirements on embodied decision-making.
Robotic manipulation benchmarks such as
RoboDojo~\citep{robodojo} primarily evaluate object interaction
and manipulation skills. In contrast, closed-loop driving benchmarks such
as Bench2Drive~\citep{b2d} require policies to navigate dynamic
traffic environments, anticipate the behavior of independently
acting agents, and balance safety with route progress.
 Therefore, it remains unclear whether generalist VLMs can
achieve competitive closed-loop driving performance without
driving-specific training, and how their generalization,
robustness, and failure modes compare with those of specialized
driving models.

To systematically characterize the closed-loop driving capabilities of generalist VLMs, we first examine whether they can drive competitively without driving-specific fine-tuning or additional learned driving modules. We then assess how robust their performance is to changes in scene representation, camera configuration and image modality. We then compare generalist VLMs with SimLingo~\citep{simlingo}, a commonly used specialist driving model, to identify the scenarios in which they outperform SimLingo and the failure modes that limit their performance. Building on this analysis, we explore whether natural-language guidance can mitigate these failure modes and improve closed-loop performance without any fine-tuning.
\begin{figure*}
  \centering
  \includegraphics[width=0.77\textwidth]{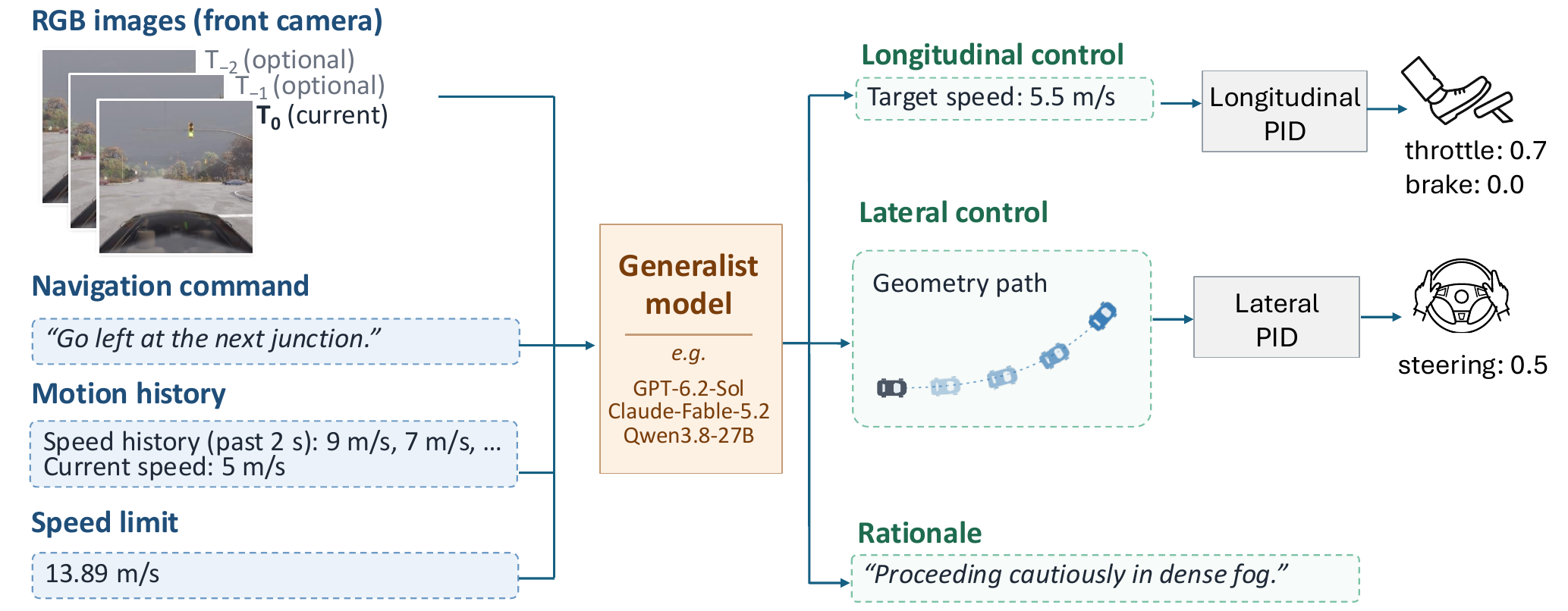}
  \caption{
  \textbf{Natural-language driving interface for generalist VLMs.} A single interface, defined entirely through prompting, lets off-the-shelf frontier VLMs drive in CARLA without fine-tuning. The model maps front-camera images, a navigation command, motion history, and the speed limit to a target speed, a 20-waypoint path, and a rationale. The VLM thus makes and explains the high-level decisions, and PID controllers from SimLingo convert them into throttle, brake, and steering. Because all models share these controllers, performance differences mainly reflect the models' decisions.
  }
  \label{fig:interface}
  \vspace{-9pt}
\end{figure*}

To this end, we systematically evaluate
frontier generalist VLMs from OpenAI and Anthropic in the
CARLA simulator~\citep{carla} using two closed-loop driving benchmarks,
Bench2Drive~\citep{b2d} and Fail2Drive~\citep{f2d}.
As illustrated in Fig.~\ref{fig:interface}, each model
receives the current ego-vehicle state, camera observations
(optionally augmented with historical frames), ego-motion
history from the preceding two seconds, and a high-level
navigation command (e.g., turning left at the next intersection).
Based on these inputs, the models generate a target speed
and a geometric path, which serve as references for
longitudinal and lateral control, respectively.
We additionally prompt the models to generate textual
rationales alongside their driving decisions, enabling
qualitative inspection of their stated reasoning.
Two PID controllers then convert the predicted target
speed and geometric path into low-level vehicle commands,
including throttle, brake, and steering.
This interface enables closed-loop evaluation without
modifying model parameters or introducing additional
learned driving modules.

Our main findings are summarized as follows:

\begin{adjustwidth}{0.5cm}{0.5cm}

\noindent\textbf{(1) Competitive closed-loop performance
and strong generalization.}
Generalist VLMs achieve, without any fine-tuning, closed-loop driving performance
comparable to that of the specialist model SimLingo on
Bench2Drive and the base scenarios of Fail2Drive.
On the generalization scenarios of Fail2Drive, they outperform SimLingo by a wide margin, which suggests that general-purpose models can rival specialist driving models.

\par\medskip
\noindent\textbf{(2) Robustness to observation shifts.}
Generalist VLMs maintain relatively stable closed-loop
performance across changes in 
scene representation
(e.g., front-view RGB images to bird's-eye-view semantic maps),
camera configuration (e.g., a $110^\circ$ front-view camera
to a $120^\circ$ fisheye camera), and image modality
(e.g., RGB images to edge or depth maps).
SimLingo, by contrast, degrades considerably under the same shifts. This gap highlights the flexibility of generalist VLMs in handling heterogeneous visual inputs.

\par\medskip
\noindent\textbf{(3) Strong collision avoidance in
counterfactual rollouts.}
To compare \gptSixTwoSol~and SimLingo on avoidable collisions, we first let SimLingo drive and record the states shortly before each collision it encounters. We then query \gptSixTwoSol~on
these states in an open-loop manner and use the rollout mechanism in RoG-DAgger~\citep{rog-dagger} to
estimate whether its predicted actions would lead to collisions. In these counterfactual rollouts, \gptSixTwoSol~avoids a substantial share of the collisions, achieving 24.6, 49.3, and
7.7 percentage points lower predicted collision rate for factual time-to-collision
intervals of $0$--$0.5$, $0.5$--$1.0$, and
$1.0$--$2.0\,\mathrm{s}$, respectively. Further ablations show that this advantage cannot be explained by access to temporal observations alone, pointing to more effective decision-making in safety-critical situations.

\par\medskip
\noindent\textbf{(4) 
Natural-language instructions enable
adaptive driving behavior without fine-tuning.
}
Despite its strong collision avoidance,
\gptSixTwoSol~
times out on more episodes,
resulting in lower route completion.
Our analysis links these timeouts to overly conservative driving, particularly
a reluctance to navigate through dense traffic.
To address this, 
we introduce two prompting
strategies: explicit driving instructions and actor-aware
chain-of-thoughts reasoning. The former encourages route progress through explicit
instructions for navigating obstacles and junctions,
while the latter requires the model to identify relevant
traffic participants and estimate their positions and
motions before planning.
Both improve driving performance
on Bench2Drive and Fail2Drive, allowing
\gptSixTwoSol~to outperform SimLingo. We further observe performance improvements
with \fableFiveTwo, suggesting that the benefits
of these prompting strategies are not limited
to a single model family.
More broadly, this highlights the potential for
natural-language control of driving behavior,
from adjusting driving styles and safety margins
to accommodating explicit user preferences,
without requiring \mbox{model fine-tuning.}

\end{adjustwidth}

%%%%%%%%%%%%%%%%%%%%%%%%%%%%%%%%%%%%%%%%%%%%%%%%%%%%%%%%%%%%%%%%%%%%%%%%%%%
\section{Related Work}

%%%%%%%%%%%%%%%%%%%%%%%%%%%%%%%%%%%%%%%%%%%%%%%%%%%%%%%%%%%%%%%%%%%%%%%%%%%
\subsection{Specialist Vision-Language Models for Automated Driving}
Recent advances in vision-language models (VLMs) have
motivated their adaptation to automated driving, leveraging
their scene understanding and broad world knowledge
\citep{drivelm,vl4ad,focus}.
Such adaptations typically involve driving-specific
architectural modifications, including specialized
trajectory prediction heads based on multilayer
perceptrons~\citep{simlingo} or
flow matching~\citep{alpamayo}.
These architectures are subsequently trained or
fine-tuned on driving-specific datasets
to acquire driving capabilities~\citep{drivelm,pdm_lite},
giving rise to vision-language-action (VLA) models.
Recent methods such as SimLingo~\citep{simlingo}, ORION~\citep{orion}, and AutoVLA~\citep{autovla} have primarily focused on improving the alignment between visual observations, language instructions, and driving actions.
Despite achieving strong closed-loop driving performance,
these models are predominantly trained on offline driving
datasets, where the training distribution does not necessarily reflect the states encountered during
closed-loop execution~\citep{dagger}.
Furthermore, driving-specific fine-tuning may compromise
the general-purpose capabilities acquired during
pretraining~\citep{forgetting}.

%%%%%%%%%%%%%%%%%%%%%%%%%%%%%%%%%%%%%%%%%%%%%%%%%%%%%%%%%%%%%%%%%%%%%%%%%%%
\subsection{Generalist Vision-Language Models for Automated Driving}
While recent studies on driving VLAs focus on adapting pre-trained VLMs, the related field of robotic manipulation has explored a different direction: using frontier VLMs like OpenAI's GPT and Anthropic's Claude models directly. This maintains general-purpose capabilities by avoiding degradation during fine-tuning on robotics-specific datasets. Existing approaches span high-level planning~\citep{systematic_gpt6, harness_vla}, executable policy generation~\citep{code_as_policy,aspire, agent_as_policy}, and direct action generation through predefined control interfaces~\citep{unexpected_policy, show_harness, su2026astra}. As mentioned in Sec.~\ref{sec:intro}, there are fewer studies in automated driving and these findings cannot be directly transferred to automated driving because of the differences between the two tasks. 

DrivingBench~\citep{drivingbench2026v2} is most closely related to our work in its evaluation of generalist models as standalone driving agents. It enables generalist models to control a physical vehicle by specifying target speeds, steering commands, and action durations. Although it provides valuable evidence of real-world driving capabilities, its evaluation is restricted to low-speed navigation along cone-defined courses, without the interactive traffic scenarios commonly encountered in urban driving. 
Bench2Drive-VL~\citep{b2d_vl} is complementary to DrivingBench. It extends the commonly used Bench2Drive benchmark in CARLA simulation to support closed-loop evaluation of VLMs across different driving scenarios including urban driving, highway and other driving scenarios with diverse speed ranges. However, its control interface restricts model outputs to eight discrete lateral and four discrete longitudinal decisions, delegating the generation of geometric paths and target speeds to downstream rule-based control modules. Such an abstraction facilitates high-level behavioral evaluation but limits the assessment of fine-grained spatial reasoning and motion planning capabilities. 
More recently, AutoAgent0~\citep{autoagent0} incorporates generalist models into an agentic driving framework to construct alternative motion proposals when specialist driving policies produce unreliable trajectories. It demonstrates the benefits of integrating generalist models into automated \mbox{driving systems}. 

Our work adopts Bench2Drive and Fail2Drive as evaluation benchmarks but provides a continuous interface with a target speed for longitudinal control and a geometric path for lateral control. This enables a more fine-grained evaluation of spatial reasoning and motion planning. Unlike AutoAgent0, our primary objective is to characterize the standalone driving capabilities of generalist models instead of applying generalist models to improve system-\mbox{level robustness}.

%%%%%%%%%%%%%%%%%%%%%%%%%%%%%%%%%%%%%%%%%%%%%%%%%%%%%%%%%%%%%%%%%%%%%%%%%%%
\section{Evaluating Frontier VLMs as Driving Models}
%%%%%%%%%%%%%%%%%%%%%%%%%%%%%%%%%%%%%%%%%%%%%%%%%%%%%%%%%%%%%%%%%%%%%%%%%%%
\subsection{Natural-Language Interface and Closed-Loop Deployment}

To enable generalist VLMs to drive directly in CARLA, we define a unified input-output interface entirely through natural-language (Fig.~\ref{fig:interface}, the full prompt is given in App.~\ref{app:full_prompt}). This lets us evaluate off-the-shelf models without any fine-tuning. The system prompt tells the model to drive safely and smoothly while following general traffic rules. It also describes the camera calibration: the camera's position and orientation relative to the vehicle, its projection type (e.g., perspective or fisheye), and its field of view. At each decision step, the prompt supplies an RGB image from the front-facing camera. This image can optionally be supplemented with historical frames, which give the model temporal context for estimating how surrounding actors are moving. The prompt also includes a language-based navigation instruction, the ego-vehicle state (current speed and speed history over the preceding two seconds), and the current speed limit. In response, the model must output a target speed for longitudinal control, a geometric path of 20 waypoints spaced 1~m apart for lateral control, and a rationale explaining its driving decision, all in a standard JSON format. Structured responses can be extracted directly, which avoids the information loss that can occur when free-form responses are parsed with an LLM-as-judge~\citep{llm_judge_loss}. Sec.~\ref{sec:camera_robustness} examines the effects of different scene representations, camera configurations, and image modalities.

We convert the model's outputs into low-level steering, throttle, and brake commands using the PID controllers from SimLingo~\citep{simlingo}. Using the same controllers reduces
confounding differences in low-level
control between the models. Most frontier generalist VLMs are closed-source and slow and costly to query, so we query the model at 4~Hz rather than at the 20~Hz simulation frequency. At each 4~Hz update, the model receives a fresh observation, and CARLA pauses until the model returns its decision. Between updates, CARLA and the PID controllers run at 20~Hz. At every simulation tick, the longitudinal PID uses the current speed to reach and maintain the target speed, and the lateral PID steers the vehicle along the remaining portion of the planned path.

A route is terminated early if the model fails to produce a valid structured response, or if it generates an excessively long output because of degenerate repetition~\citep{degeneration}. To further reduce inference costs, we impose a maximum
route duration of 1,000 simulation ticks (50 s at 20 Hz)
and run a privileged expert in parallel to detect
persistent failures to make progress. A route is
terminated early if the ego vehicle remains stationary
for 200 consecutive ticks (10 s) while the model
continues to command a stop despite the expert
indicating that proceeding is feasible
(see App.~\ref{app:overtime-finishability} for details).
For a fair comparison, we re-evaluate the expert and the specialist VLM on the same benchmarks under this protocol.

%%%%%%%%%%%%%%%%%%%%%%%%%%%%%%%%%%%%%%%%%%%%%%%%%%%%%%%%%%%%%%%%%%%%%%%%%%%
% \vspace{-10mm}
\subsection{Open-Loop Counterfactual Evaluation of Driving Actions}
\label{sec:open_loop_eval}

Beyond closed-loop evaluation, we record the driving states encountered during CARLA simulations so that models can be compared under controlled conditions. From each recorded state, we use the ego-vehicle and surrounding-actor rollout mechanism of RoG-DAgger~\citep{rog-dagger} to simulate the scene forward over a horizon of two seconds and determine whether a model's predicted longitudinal and lateral actions would lead to a collision. Because every model starts from identical initial conditions, this setup lets us compare alternative predictions counterfactually. It is especially useful in the safety-critical states that come just before potential failures. Finally, we evaluate longitudinal and lateral actions separately: when we roll out one predicted action, we hold the other at its recorded value. This lets us measure how much each action contributes to collision risk.

%%%%%%%%%%%%%%%%%%%%%%%%%%%%%%%%%%%%%%%%%%%%%%%%%%%%%%%%%%%%%%%%%%%%%%%%%%%
\section{Experiments}
\begin{figure*}[t]
  \centering
  \includegraphics[width=\textwidth]{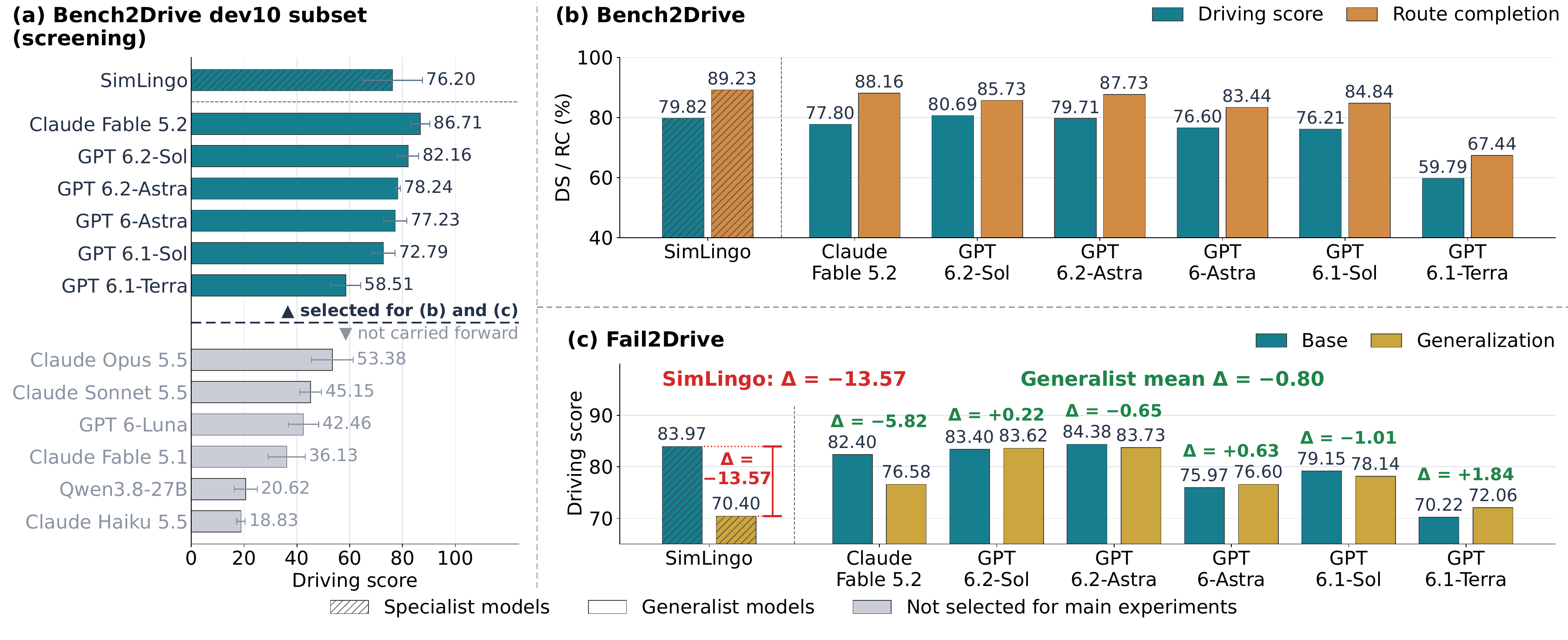}
  \caption{\textbf{Model screening and main closed-loop driving results.}
    (a)~Screening on the Bench2Drive Dev10 subset (10 routes): mean driving score $\pm$ standard
    deviation over three trials. Only models at or above GPT~6.1-Terra are carried forward to (b) and (c);
    the remaining models are shown in grey. 
    %Qwen3.8-27B uses low reasoning effort.
    (b)~Driving score and route completion on the full Bench2Drive benchmark (220 routes).
    (c)~Driving score on Fail2Drive (200 routes) for the Base and Generalization sets (100 routes
    each). $\Delta$ = Generalization $-$ Base: SimLingo drops by 13.57 points, while generalist models
    decrease by only 0.80 points on average.
    Hatched bars denote the specialist driving model SimLingo; all other models are generalists.}
  \label{fig:main_results}
\end{figure*}
\begin{figure*}[t]
  \centering
  \includegraphics[width=\textwidth]{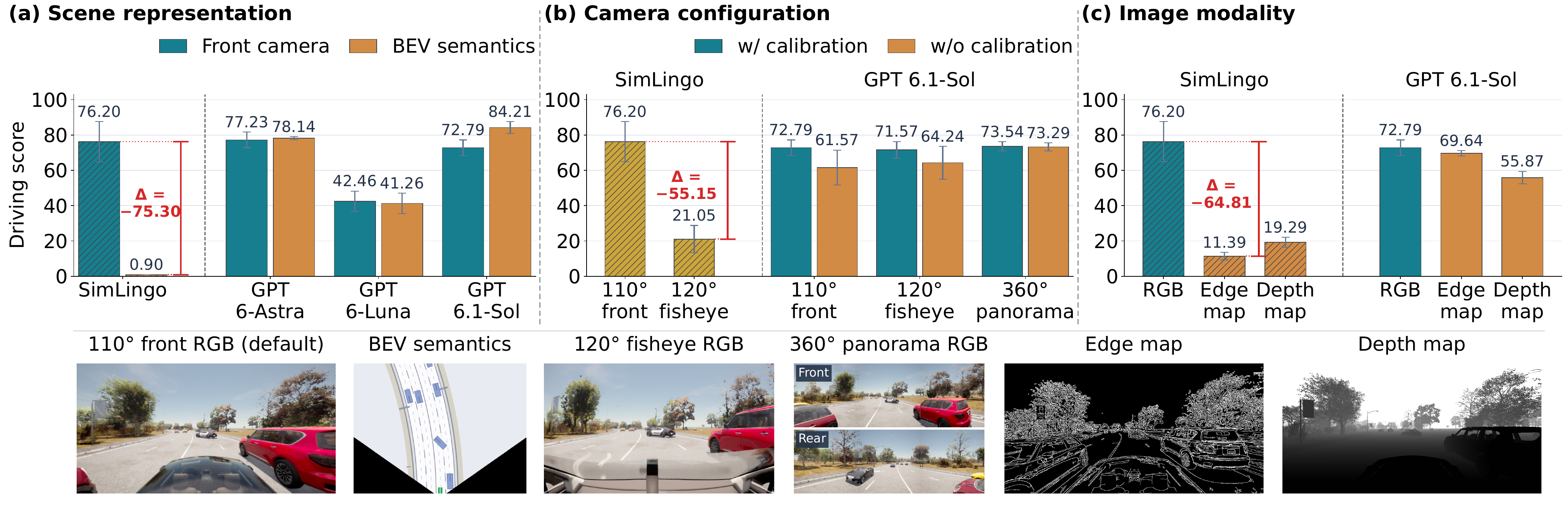}
  \caption{\textbf{Frontier generalist VLMs are robust to observation shifts, whereas the specialist SimLingo is not.}
  Driving scores on the Bench2Drive Dev10 subset. Bars show the mean and standard deviation over three trials. In each panel, only the model's input changes; routes, weather, and all other settings stay fixed. Hatched bars are SimLingo, which is trained on front-camera RGB images and evaluated zero-shot on every other input. The red $\Delta$ marks its change from that training input. (a) scene representation: the front-camera image vs. a rendered, occlusion-masked bird's-eye-view (BEV) semantic map. (b) camera configuration: \gptSixOneSol~with a 110$^\circ$ front camera, a 120$^\circ$ fisheye, and a 360$^\circ$ panorama, each with and without camera calibration in the prompt; SimLingo with the 110$^\circ$ front camera and the fisheye. (c) image modality: the 110$^\circ$ front RGB image, its Canny edge map, and a depth image with the same pose and FOV.
  }
  \vspace{-5mm}
  \label{fig:ablation-robustness}
\end{figure*}
\subsection{Experimental Setup}
We evaluate the driving performance of frontier VLMs on the B2D and F2D benchmarks. We make minor adjustments to the benchmark scenarios to
accommodate our camera setup and simulation time budget,
as detailed in the App.~\ref{app:benchmark_adapt}. B2D comprises 44 scenario
types across 220 routes, assessing fundamental driving
capabilities such as lane following, lane changing,
overtaking, obstacle avoidance, and intersection
navigation. F2D consists of 100 paired routes, each
containing a base scenario and a generalization scenario.
While the base scenarios assess driving capabilities
similar to those in B2D, the generalization scenarios
introduce novel assets (e.g., animals) and modified
scene configurations (e.g., blocked roads) to evaluate
model robustness under scenario perturbations. 

We measure driving performance with two standard metrics: Route Completion (RC) and Driving Score (DS). RC is the percentage of the route the ego vehicle completes, which reflects its ability to make progress toward the destination. DS multiplies RC by an infraction penalty that shrinks as infractions such as collisions and traffic-rule violations add up, with more severe infractions penalized more heavily. RC therefore captures progress alone, while DS rewards progress only when it is achieved safely and in line with traffic rules.

We evaluate a diverse set of generalist VLMs from OpenAI
and Anthropic, along with Qwen3.8-27B~\citep{qwen3827b} as a representative
locally deployable model. Unless otherwise specified,
the visual input consists of three RGB frames captured
by a front-facing camera with a $110^\circ$ field of view:
the current frame and two historical frames, sampled
at 0.25\,s intervals. We adopt the same camera calibration
parameters as SimLingo to ensure consistency in the
visual input configuration. SimLingo is used for comparison since it is a representative specialist VLM for driving.
For all OpenAI and Anthropic models, we use high reasoning
effort, whereas the Qwen model is evaluated with low reasoning effort to maintain comparable reasoning lengths across models.
Additional ablation studies on visual history and reasoning effort are presented in
App.~\ref{app:setup_ablation}.

%%%%%%%%%%%%%%%%%%%%%%%%%%%%%%%%%%%%%%%%%%%%%%%%%%%%%%%%%%%%%%%%%%%%%%%%%%%
\subsection{Frontier VLMs are Strong Closed-Loop Drivers}
Evaluating every candidate model on the full B2D benchmark would be too costly. We therefore start with an initial pool of 12 generalist VLMs and screen them on a modified version
of Dev10, a 10-route subset introduced in~\citep{drive_transformer}. Each candidate is evaluated three times to account for run-to-run variability. From this pool, we select the 6 best-performing models by mean DS for the full evaluation:
\fableFiveTwo,
\gptSixTwoAstra, \gptSixTwoSol, \gptSixOneSol,
\gptSixOneTerra, and \gptSixAstra~for the main experiments. See Fig.~\ref{fig:main_results}(a) for driving scores on this subset.
Notably, Qwen3.8-27B and Claude Haiku 5.5 achieve
substantially lower scores than the selected models.
Qwen3.8-27B frequently generates excessively long
reasoning responses that exceed the maximum completion
token limit, resulting in truncated outputs.
In contrast, Claude Haiku 5.5 frequently fails to
adhere to the prescribed output format, often omitting
the required geometric trajectory. These observations
highlight that reliable instruction following and
structured motion-plan generation remain important
prerequisites for deploying generalist VLMs as
closed-loop \mbox{driving agents}.

For the main experiments on B2D and F2D, we evaluate
each model once due to the high inference costs
associated with frontier VLMs. Although this limits
our ability to quantify run-to-run variability,
the larger evaluation sets provide broad coverage
of driving scenarios and enable comparisons across
diverse driving conditions. Under our 4\,Hz, 1,000-ticks evaluation protocol,
SimLingo scores 79.82 on B2D, 5.25 points below
the reported 85.07, while its F2D Base (83.97)
and Generalization (70.40) scores remain comparable
to the original results.

Fig.~\ref{fig:main_results}(b) presents the results
on B2D. All selected frontier generalist VLMs,
except \gptSixOneTerra, achieve DS and RC comparable to those of
SimLingo. In contrast, \gptSixOneTerra~achieves
substantially lower scores, primarily due to its
limited route progress, as reflected by its lower RC.
Our observations suggest that this model exhibits
overly conservative driving behavior.

The results on F2D, shown in
Fig.~\ref{fig:main_results}(c), reveal a different
pattern. On the base scenarios, \fableFiveTwo,
\gptSixTwoSol, and \gptSixTwoAstra~achieve
performance comparable to SimLingo, whereas
\gptSixOneSol, \gptSixAstra, and \gptSixOneTerra~obtain slightly lower scores.
However, a more pronounced difference emerges
on the generalization scenarios. SimLingo exhibits
a substantial decrease in Driving Score
($\Delta \mathrm{DS} = -13.57$) relative to its
performance on the base scenarios, suggesting
sensitivity to scenario perturbations and potential
overfitting to conventional CARLA driving scenarios.
In contrast, frontier generalist VLMs exhibit
a considerably smaller average performance decrease
($\Delta \mathrm{DS} = -0.8$).
This suggests that generalist VLMs are less sensitive
to the tested scenario perturbations, potentially
benefiting from the broader world knowledge acquired
during pretraining without driving-specific fine-tuning.

%%%%%%%%%%%%%%%%%%%%%%%%%%%%%%%%%%%%%%%%%%%%%%%%%%%%%%%%%%%%%%%%%%%%%%%%%%%
\subsection{Generalist VLMs Exhibit Greater Robustness to Observation Shifts}
\label{sec:camera_robustness}
We investigate the robustness of generalist VLMs to changes
in visual representation, camera configuration, and image
modality using the B2D Dev10 subset. Each model is evaluated
three times \mbox{per route}.
Further implementation details and experimental
configurations are provided in
App.~\ref{app:visual_robustness}.

We first analyze whether driving capabilities
generalize across different scene representations.
In addition to the default front-view RGB images,
we consider a structured scene representation
commonly used in classical automated driving systems, where map and lane information, as well as the positions of
static and dynamic objects are explicitly represented.
To approximate the visibility constraints of
the original camera observations, we filter
scene objects based on their visibility in
the front-camera view before rendering them
as BEV semantic maps. We render the remaining scene
information as RGB bird's-eye-view (BEV) semantic
maps and provide them directly as model inputs.
As shown in Fig.~\ref{fig:ablation-robustness}(a),
replacing front-view RGB images with BEV semantic maps
causes SimLingo's DS to collapse from 76.20 to 0.90. Despite being built
upon a pretrained VLM, SimLingo exhibits limited
generalization to a scene representation that differs
from its driving-specific training configuration.
In contrast, \gptSixOneSol~improves from 72.79 to
84.21, demonstrating its ability to interpret
alternative scene representations and leverage
explicit geometric and semantic information for
driving decisions.

We further examine robustness to changes in camera
configuration, as shown in
Fig.~\ref{fig:ablation-robustness}(b).
Beyond the default $110^\circ$ pinhole camera
configuration adopted from SimLingo, we evaluate
a $120^\circ$ fisheye camera configuration from the
NVIDIA PhysicalAI-AV dataset~\citep{pav_dataset}
and a $360^\circ$ panoramic camera configuration
from LEAD~\citep{lead}.
Switching to the fisheye camera causes a substantial
performance degradation for SimLingo
($\Delta\mathrm{DS}=-55.15$).
In contrast, \gptSixOneSol~maintains relatively stable
performance across fisheye and panoramic configurations
when camera calibration is provided, with a maximum
decrease of only 1.22 DS points.
Furthermore, removing camera calibration parameters
reduces the driving performance of \gptSixOneSol,
suggesting that the model utilizes calibration
information to adapt its driving decisions to
different camera configurations.

Finally, we test whether driving capabilities generalize to image modalities very different from RGB and, to this end, replace the camera input with edge maps and depth maps (see Fig.~\ref{fig:ablation-robustness}(c)). The specialist model SimLingo degrades severely under this shift, losing 60.86 DS points on average. In contrast, \gptSixOneSol~loses only 10.09 points, a roughly six-fold smaller drop. Taken together with the preceding experiments, these results suggest that the generalist model's driving competence is, unlike SimLingo, not tied to the appearance of conventional camera images. Instead, it may rest on a more abstract understanding of scene structure that carries over to very different visual inputs.

%%%%%%%%%%%%%%%%%%%%%%%%%%%%%%%%%%%%%%%%%%%%%%%%%%%%%%%%%%%%%%%%%%%%%%%%%%%
\subsection{Where Generalist VLMs Succeed and Fail in Closed-Loop Driving}
\begin{wraptable}{r}{0.6\columnwidth}
\centering
\small
\vspace{-5mm}
\caption{\textbf{Infraction events by failure type}, summed over Fail2Drive and
Bench2Drive. The lower count in each row is in bold. A collision counts as
\emph{avoidable} if the struck actor was identifiable in the
\(110^\circ\) front camera at least \(2\)\,s before impact and the ego vehicle could have taken action to avoid the collision. Overtime includes over time budget and
a consistent disagreement with an expert; it is \emph{not finishable} when the route could not
be completed within the time budget because the
 traffic light never turned green.}
\label{tab:route-failure-breakdown}
% \vspace{4pt}
\small
\begin{tabular}{@{}lr@{\ }rr@{\ }r@{}}
\toprule
\textbf{Failure Type}
    & \multicolumn{2}{c}{\textbf{\gptSixTwoSol}}
    & \multicolumn{2}{c@{}}{\textbf{SimLingo}} \\
\midrule
Collision
    & \textbf{55} & (35.3\%) & 104 & (51.7\%) \\
\quad Avoidable
    & \textbf{16} & (10.3\%) & 78 & (38.8\%) \\
\quad Other
    & 39 & (25.0\%) & \textbf{26} & (12.9\%) \\
Overtime
    & \textbf{69} & (44.2\%) & 70 & (34.8\%) \\
\quad Finishable within budget
    & \textbf{65} & (41.7\%) & 67 & (33.3\%) \\
\quad Not finishable within budget
    & 4 & (2.6\%) & \textbf{3} & (1.5\%) \\
Out of lane
    & \textbf{3} & (1.9\%) & 4 & (2.0\%) \\
Route deviation
    & 20 & (12.8\%) & \textbf{15} & (7.5\%) \\
Red-light or stop-sign violation
    & 4 & (2.6\%) & \textbf{3} & (1.5\%) \\
Failure to yield to emergency vehicle
    & 5 & (3.2\%) & 5 & (2.5\%) \\
\midrule
Total failures
    & \textbf{156} & (100.0\%) & 201 & (100.0\%) \\
\bottomrule
\end{tabular}
\vspace{-2mm}
\end{wraptable}
To better understand the strengths and limitations of generalist VLMs
in closed-loop driving, we analyze their failure patterns
on B2D and F2D, using the specialist driving model SimLingo
as a reference. We focus on \gptSixTwoSol~as a representative
generalist VLM because it achieves performance comparable
to other frontier models, including \gptSixTwoAstra~and
\fableFiveTwo, while offering relatively low inference costs
that enable more extensive analyses.
Table~\ref{tab:route-failure-breakdown} summarizes the failure
patterns of the two models. \gptSixTwoSol~encounters substantially
fewer collisions than SimLingo (55 versus 104), with a particularly
large difference in avoidable collisions (16 versus 78).
However, \gptSixTwoSol~exhibits more route deviations
(20 versus 15) and a higher proportion of overtime failures
(44.2\% versus 34.8\%), despite similar absolute overtime counts.
These findings suggest that \gptSixTwoSol~achieves stronger
collision avoidance but may struggle to maintain sufficient
route progress. We investigate these two aspects separately
in the following subsections.
Definitions of avoidable collisions and the criteria for
distinguishing finishable from non-finishable overtime
are provided in Apps.~\ref{app:avoidable_collision}
and~\ref{app:overtime-finishability}, respectively.

%%%%%%%%%%%%%%%%%%%%%%%%%%%%%%%%%%%%%%%%%%%%%%%%%%%%%%%%%%%%%%%%%%%%%%%%%%%%%
\subsubsection{\gptSixTwoSol~Outperforms SimLingo via Stronger Collision Avoidance}\label{sec:collision_avoidance}
\begin{figure*}[t]
    \centering
    \begin{minipage}[t]{0.49\textwidth}
        \centering
        \includegraphics[width=\linewidth]{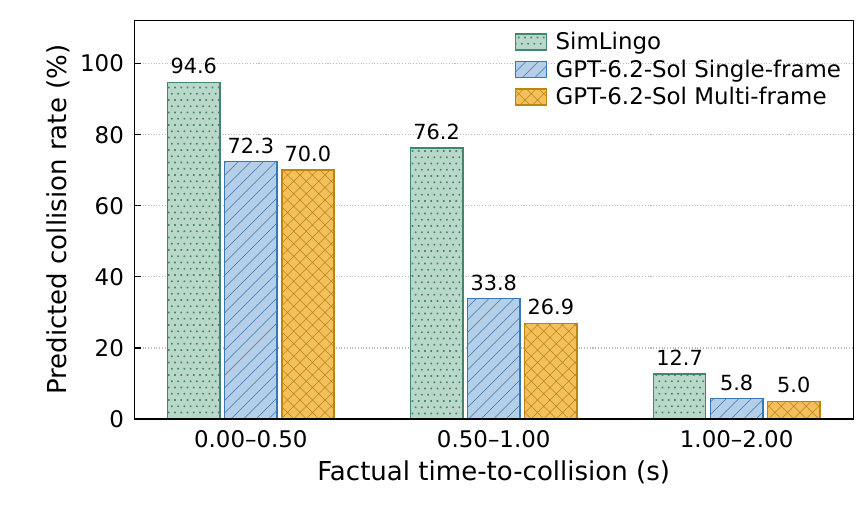}
        \captionof{figure}{
            \textbf{Predicted collision rates for SimLingo and \gptSixTwoSol with single or multi-frame input.}
            \gptSixTwoSol exhibits substantially lower predicted collision
            rates than SimLingo, particularly when
collisions are imminent.}
        \label{fig:collision-rates-by-factual-ttc}
    \end{minipage}
    \hfill
    \begin{minipage}[t]{0.49\textwidth}
        \centering
        \includegraphics[width=\linewidth]{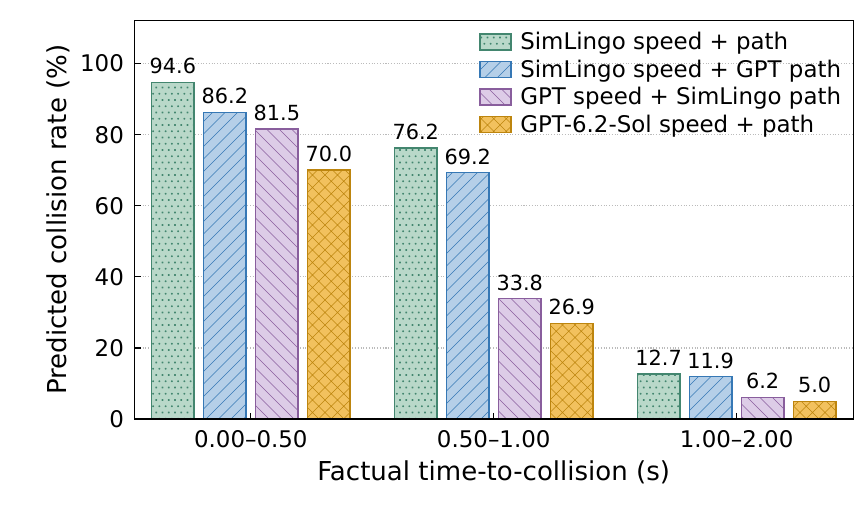}
        \captionof{figure}{
            \textbf{Predicted collision rates for SimLingo,
            Sol-6.2 multi-frame, and their path and target-speed
            swaps.}
            Swapping the target speed has a much larger
            effect on collision prediction than swapping the geometric path.}
        \label{fig:sol62-multiframe-rollout-ablation}
    \end{minipage}
    \vspace*{-15pt}
\end{figure*}
To better understand \gptSixTwoSol's advantage in avoiding collisions, we compare its decisions with SimLingo's in identical safety-critical situations. We first let SimLingo drive and record the states shortly before each collision it encounters. From each recorded state, we query each model for its driving decision and apply the open-loop counterfactual evaluation from Sec.~\ref{sec:open_loop_eval}. That is, we roll the ego vehicle and surrounding actors forward under the model's predicted actions and check whether a collision would occur. Because all models are evaluated from identical
initial states using the same rollout mechanism,
differences in predicted collision rates reflect
differences in their driving decisions under
the rollout assumptions.
To assess the contribution of temporal information, we evaluate two configurations of \gptSixTwoSol: the default multi-frame configuration with two historical frames and a single-frame variant using only the current observation.

As shown in Fig.~\ref{fig:collision-rates-by-factual-ttc},
both configurations achieve substantially lower predicted
collision rates than SimLingo. In particular, the multi-frame
configuration reduces collision rates by 24.6, 49.3, and
7.7 percentage points (p.p.) for factual time-to-collision
intervals of $0$--$0.5$, $0.5$--$1.0$, and
$1.0$--$2.0\,\mathrm{s}$, respectively.
The single-frame variant exhibits only modest increases
of 2.3, 6.9, and 0.8 p.p.~relative to the multi-frame
configuration across the corresponding intervals.
These results indicate that the collision-avoidance
advantage of \gptSixTwoSol~cannot be explained solely
by access to temporal observations.

We further investigate whether this advantage originates
primarily from longitudinal or lateral decision-making.
To disentangle their contributions, we exchange the
predicted geometric paths and target speeds between
\gptSixTwoSol~and SimLingo while keeping the other
component unchanged. As shown in
Fig.~\ref{fig:sol62-multiframe-rollout-ablation},
combining SimLingo's geometric path with \gptSixTwoSol's
target speed substantially reduces predicted collision
rates across all time-to-collision intervals. In contrast,
combining \gptSixTwoSol's geometric path with SimLingo's
target speed yields a smaller reduction.
Together, these findings suggest that \gptSixTwoSol's
stronger collision avoidance is primarily associated
with more effective longitudinal decision-making,
rather than additional temporal observations or
improved lateral planning alone.

\subsubsection{\gptSixTwoSol~Frequently Times Out at Obstacles and Junctions}
\begin{figure*}[t]
    \centering
    \begin{minipage}[t]{0.49\textwidth}
        \centering
        \includegraphics[width=\linewidth]{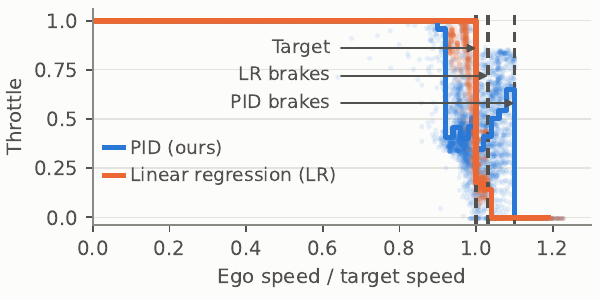}
        \captionof{figure}{
            \textbf{Throttle/brake vs.~speed ratio} for our PID and the expert's LR controller on shared logged states. Dots: individual ticks; lines: medians. Commands match until near the target speed, so controller choice likely does not cause timeouts.
        }
        \label{fig:launch-actions}
    \end{minipage}
    \hfill
    \begin{minipage}[t]{0.49\textwidth}
        \centering
        \includegraphics[width=\linewidth]{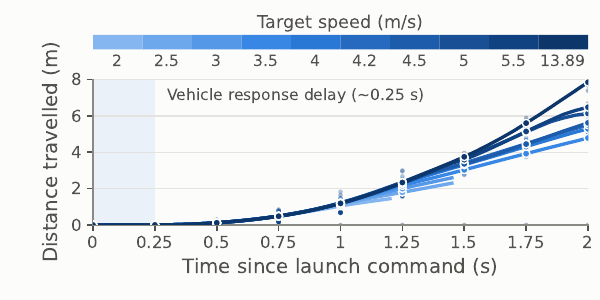}
        \captionof{figure}{
            \textbf{Launch distance from standstill.}
            Median distance traveled during the first 2\,s for each
            target speed while that target is held. Regardless of the target speed, the vehicle exhibits
a response delay of approximately 0.25\,s from standstill.
        }
        \label{fig:launch-distance}
    \end{minipage}
    \vspace{-15pt}
\end{figure*}

Despite its strong collision avoidance, \gptSixTwoSol~frequently fails to complete routes within the simulation time budget.
As shown in Tab.~\ref{tab:route-failure-breakdown}, 65 of its
69 overtime failures occur on routes that could otherwise
be completed within the evaluation budget.
We first investigate whether these failures originate from
low-level vehicle control. Fig.~\ref{fig:launch-actions}
compares the throttle commands generated by our PID controller
with those of the expert controller under identical logged
states. The controllers produce nearly identical commands
during acceleration from standstill, suggesting that
controller differences are unlikely to explain the
observed failures.

Instead, the overtime analysis in
Tab.~\ref{tab:sol_overtime_cases} reveals that the majority
of these failures occur when the model encounters static
obstacles or junctions. In particular, \gptSixTwoSol~
frequently remains stationary rather than navigating around obstacles or
proceeding through available gaps in traffic.
These observations suggest that the model's decisions
to wait or advance slowly, rather than differences in
low-level control, are a major contributor to its
overtime failures. This motivates the targeted driving
instructions investigated in the next section.
% H2: decision issue

%%%%%%%%%%%%%%%%%%%%%%%%%%%%%%%%%%%%%%%%%%%%%%%%%%%%%%%%%%%%%%%%%%%%%%%%%%%%%
\subsection{Improving Generalist-VLM Driving Through Instructions and Reasoning}

%%%%%%%%%%%%%%%%%%%%%%%%%%%%%%%%%%%%%%%%%%%%%%%%%%%%%%%%%%%%%%%%%%%%%%%%%%%%%
\subsubsection{Guiding Driving Behavior Through Explicit Instructions}

We investigate whether the frequent overtime failures of
\gptSixTwoSol~can be mitigated through explicit driving
instructions without additional training.
Motivated by the observed failures around obstacles and
junctions, we introduce three targeted instructions:
(i)~\textit{creeping}, encouraging low-speed progress when
the space ahead is clear rather than remaining stationary;
(ii)~\textit{junction progress}, requiring the model to
identify a specific reason for yielding and to proceed
when no conflicting traffic participant prevents movement;
and (iii)~\textit{static-obstacle passing}, instructing
the model to plan a maneuver around stationary obstacles
rather than waiting for them to move.

The creeping instruction is further motivated by the
vehicle's response when accelerating from standstill.
At junctions, entering a suitable traffic gap requires
timely acceleration. However, as shown in
Fig.~\ref{fig:launch-distance}, the vehicle exhibits an
approximately $0.25\,\mathrm{s}$ response delay from
standstill, largely independent of the commanded target
speed. This delay may hinder timely entry into available
traffic gaps. We therefore instruct the model to creep
forward when safe, keeping the vehicle in motion to
facilitate timely acceleration once a suitable gap appears.
The instruction also specifies a minimum creeping target
speed of $0.4\,\mathrm{m/s}$, below which the controller
treats the command as a stop.
The complete instructions are provided in
App.~\ref{app:full_prompt}

To examine how these instructions affect driving decisions,
we conduct an open-loop analysis on 3,011 logged states from
Bench2Drive and Fail2Drive routes where the model
experienced delays at junctions or static obstacles.
In all selected states, \gptSixTwoSol~originally commanded
a stop. We categorize these states according to the privileged
expert's recommendations: creeping, proceeding, or waiting.
To exclude transient recommendations caused by
briefly opening and closing traffic gaps, we require the expert
to recommend creeping for at least 0.5\,s or proceeding
for at least 1\,s. We additionally select states where
both the model and expert recommend waiting, separated
by at least 1\,s from any expert recommendation to move.
These 811 states serve as a control group for assessing
whether the instructions encourage movement when waiting
remains appropriate. During prolonged stops, we subsample
every other decision to reduce redundant observations.
Next, we replay the original observations with the additional
driving instructions and compare the resulting target speeds
with the logged decisions.

As shown in Tab.~\ref{tab:driving_style_flips},
the instructions change the decision from waiting to moving
in 60.7\% of states where the expert recommends creeping
or proceeding. In contrast, only 8.8\% of the control
states where the expert recommends waiting result in
movement. This suggests that the instructions can
substantially encourage route progress while largely
preserving the model's tendency to wait when appropriate.

We further evaluate the instructions in closed-loop
simulation. As shown in Tab.~\ref{tab:b2d_actor_cot},
explicit driving guidance improves the driving score
from 40.3 to 59.8 on the 42 routes where the baseline
encounters overtime failures. Route completion increases
from 41.1\% to 73.4\%, while the number of completed
routes increases from 0 to 22. Together, these results
show that targeted natural-language instructions can
substantially improve route progress and closed-loop
driving performance without modifying model parameters.

%%%%%%%%%%%%%%%%%%%%%%%%%%%%%%%%%%%%%%%%%%%%%%%%%%%%%%%%%%%%%%%%%%%%%%%%%%%%%
\subsubsection{Actor-Aware Chain-of-Thought Reasoning Further Improves Driving}
\begin{table}[t]
\centering
\small

% ===== Left table: Driving instructions =====
\begin{minipage}[t]{0.48\columnwidth}
  \centering
  \setlength{\tabcolsep}{3pt}
  \caption{
    \textbf{Effect of explicit driving instructions on
    agreement with the privileged expert.}
    Open-loop evaluation on logged states in which initially
    \gptSixTwoSol commanded a stop.
    We report changes in agreement with the expert after
    adding driving instructions.
    Expert-wait states serve as a control group.
    The instructions encourage movement when appropriate,
    with only a modest increase in undesired movement.
  }
  \label{tab:driving_style_flips}

  \vspace{3pt}
  \begin{tabular}{@{}lrc@{}}
    \toprule
    \textbf{Expert decision}
    & \makecell{\textbf{Changed}\\\textbf{/ states}}
    & \makecell{$\boldsymbol{\Delta}$ \textbf{Agreement}\\
                \textbf{(p.p.)} $\uparrow$} \\
    \midrule
    Move (creep/proceed)
    & 1,336 / 2,200 & \textbf{+60.7} \\
    Wait (control)
    & 71 / 811 & $-8.8$ \\
    \bottomrule
  \end{tabular}
\end{minipage}
\hfill
% ===== Right table: Actor-aware CoT =====
\begin{minipage}[t]{0.48\columnwidth}
  \centering
  \setlength{\tabcolsep}{3pt}
  \caption{
    \textbf{Accuracy of the intermediate actor predictions
    from actor-aware CoT.}
    Open-loop evaluation on logged Bench2Drive states.
    Predicted actors are matched one-to-one with ground-truth
    actors by image position (within 100\,px).
    Actors are ranked by criticality based on distance
    and closing speed.
    The last row reports the recall of actors involved
    in subsequent collisions.
  }
  \label{tab:actor_cot_perception}

  \vspace{3pt}
  \begin{tabular}{@{}lcc@{}}
    \toprule
    \textbf{Metric}
    & \makecell{\textbf{Top-5}\\\textbf{actors}}
    & \makecell{\textbf{Top-1}\\\textbf{actor}} \\
    \midrule
    \addlinespace[3pt]
    Recall $\uparrow$ & 73.7\% & 91.9\% \\
    Precision $\uparrow$ & 99.9\% & --- \\
    \midrule
    \addlinespace[3pt]
    Image position error $\downarrow$ & 5\,px & --- \\
    Distance error $\downarrow$ & 1.0\,m & 0.7\,m \\
    \midrule
    \addlinespace[3pt]
    Speed error $\downarrow$ & 1.5\,m/s & 1.1\,m/s \\
    \midrule
    Struck actor recall $\uparrow$
    & \multicolumn{2}{c}{88.3\%} \\
    \bottomrule
  \end{tabular}
\end{minipage}

\end{table}

We further analyze whether explicit reasoning about
surrounding actors can improve driving decisions. To this end, we introduce an actor-aware reasoning
prompt~\citep{cot} that requires the model to first identify
up to five relevant vehicles, cyclists, or pedestrians,
including moving road users and stationary vehicles that
occupy or block the ego vehicle's path.
Actors are ordered by how soon they could reach the ego
vehicle's path.
For each actor, the model reports its type, color,
normalized bounding-box center in the current front-camera
image, estimated distance to the ego vehicle, and speed
estimated from the camera history.
The model then generates a target speed, trajectory, and
brief rationale in the same JSON response, consistent
with the identified actors.

We sample 519 states from logged Bench2Drive rollouts:
295 states where the logged policy commanded a stop while
the shadow expert would proceed, 97 where both commanded
a stop despite visible moving traffic, and 127 sampled
0.25--1.5\,s before the first collision with another road user.
In 77 of the pre-collision states, the colliding actor
occupies at least 100 visible pixels in the front-camera image. We rank vehicles, cyclists, and pedestrians with at least
100 visible pixels in the front image by increasing
$d/\max(v_{\mathrm{closing}}, 2\,\mathrm{m/s})$,
where $d$ is the planar distance to the actor and
$v_{\mathrm{closing}}$ is the ego vehicle's velocity minus
the actor's velocity, projected along the direction from
the ego vehicle to the actor (positive when the gap shrinks).
The first actor is the most critical, and the first five
(or all eligible actors if fewer than five qualify)
form the top-5.

Tab.~\ref{tab:actor_cot_perception} evaluates the accuracy
of these intermediate predictions. The model achieves
91.9\% recall for the most critical actor, with a median
distance error of only 0.7\,m and a median speed error of
1.1\,m/s for moving actors. Furthermore, the actor
involved in an impending collision is identified in
88.3\% of the evaluated pre-collision states.
As shown in Tab.~\ref{tab:b2d_actor_cot}, actor-aware reasoning with guiding
instructions further increases the driving score
from 59.8 to 63.5 and the number of successful
routes from 11 to 15. Preliminary results with \fableFiveTwo~also show
improved driving performance (DS: 52.5 to 56.9)
on the selected overtime routes, suggesting that
the benefits are not limited to GPT models. The full benchmark results in
Tab.~\ref{tab:sol62-prompt-comparison} demonstrate that
these improvements extend beyond the selected failure cases,
with driving score improvements of 4.29 points on B2D
and 2.91 points on F2D Base. 
These findings suggest that explicit task decomposition
can improve closed-loop driving performance while providing
interpretable intermediate predictions about surrounding
traffic participants.

\begin{table}[t]
  \centering
  \caption{\textbf{Closed-loop results on the 42 routes where the \gptSixTwoSol~baseline times out.}
  Routes are pooled across Bench2Drive and Fail2Drive. DS and RC denote
  mean driving score and mean route completion (\%), respectively.
  ``Completed'' counts routes that reached 100\% completion, and
  ``Success'' counts routes that finished and met their benchmark's
  infraction criteria. ``Veh.\ coll.'' counts routes with at least
  one vehicle collision. Steps is the mean number of simulation steps at
  20\,Hz until termination. Explicit driving instructions and actor-aware CoT improve
the reported driving scores and route completion. \(\dagger\) Provisional results
  over 39 of 42 routes.
  Three Fail2Drive runs ended due to API rate limits.}
  \label{tab:b2d_actor_cot}
  \vspace{4pt}
  \small
  \resizebox{\linewidth}{!}{%
    \begin{tabular}{@{}lcccccccc@{}}
      \toprule
      \multirow{2}{*}{\textbf{Model}}
      & \multicolumn{2}{c}{\textbf{Prompting}}
      & \multicolumn{6}{c}{\textbf{Closed-Loop Results}} \\
      \cmidrule(lr){2-3} \cmidrule(l){4-9}
      &
      Explicit Instr. &
      Actor CoT &
      DS\,$\uparrow$ &
      RC\,$\uparrow$ &
      Completed\,$\uparrow$ &
      Success\,$\uparrow$ &
      Veh.\ Coll.\,$\downarrow$ &
      Steps \\
      \midrule
      \gptSixTwoSol
      & \promptoff & \promptoff & 40.3 & 41.1 & 0 & 0 & \textbf{0} & 846.7 \\
      \gptSixTwoSol
      & \prompton & \promptoff & 59.8 & \textbf{73.4} & \textbf{22} & 11
      & 10 & 755.0 \\
      \gptSixTwoSol
      & \prompton & \prompton & \textbf{63.5} & 71.8 & 21
      & \textbf{15} & 7 & 767.5 \\
      \midrule
      \fableFiveTwo
      & \promptoff & \promptoff & 52.5 & 65.5 & 17 & 9 & 15 & 710.7 \\
      \fableFiveTwo\textsuperscript{\(\dagger\)}
      & \prompton & \prompton & 56.9 & 68.4 & 18 & 14 & 13 & 722.7 \\
      \bottomrule
    \end{tabular}%
  }
\end{table}

\begin{table}[t!]
  \centering
  \small
  \caption{\textbf{\gptSixTwoSol~with explicit driving instructions and actor-aware CoT} (``Tuned Prompt'') compared with the ``Baseline Prompt'' on 220 Bench2Drive routes and 100 routes per Fail2Drive split.}
  \label{tab:sol62-prompt-comparison}
  \vspace{4pt}
    \setlength{\tabcolsep}{3pt}
   \begin{tabular}{@{}lrr
    >{\columncolor{gray!15}}w{r}{1.25cm}
    rr
    >{\columncolor{gray!15}}w{r}{1.25cm}
    @{}}
  \toprule
  \multirow{2}{*}[-0.5ex]{\textbf{Benchmark}}
    & \multicolumn{3}{c}{\textbf{Driving Score} $\uparrow$}
    & \multicolumn{3}{c@{}}{\textbf{Route Completion $\uparrow$ (\%)}} \\
  \cmidrule(lr){2-4}\cmidrule(l){5-7}
    & Baseline Prompt & Tuned Prompt & \cellcolor{white} $\Delta$
    & Baseline Prompt & Tuned Prompt & \cellcolor{white} $\Delta$ \\
  \midrule
    Bench2Drive              & 80.69 & 84.98 & \(+4.29\) & 85.73 & 90.99 & \(+5.26\) \\
    Fail2Drive Base          & 83.40 & 86.31 & \(+2.91\) & 91.68 & 93.18 & \(+1.50\) \\
    Fail2Drive Gen & 83.62 & 84.35 & \(+0.73\) & 97.12 & 96.98 & \(-0.14\) \\
    \bottomrule
  \end{tabular}
\end{table}

%%%%%%%%%%%%%%%%%%%%%%%%%%%%%%%%%%%%%%%%%%%%%%%%%%%%%%%%%%%%%%%%%%%%%%%%%%%%%
\section{Discussion}

Our experiments demonstrate that frontier generalist VLMs can
achieve competitive closed-loop driving performance without
any driving-specific fine-tuning or additional learned driving
modules. As shown in Fig.~\ref{fig:main_results}, generalist
models achieve performance comparable to SimLingo on Bench2Drive
while demonstrating stronger generalization on Fail2Drive.
Their impressive robustness to observation shifts
(Fig.~\ref{fig:ablation-robustness}) and improved collision
avoidance (Fig.~\ref{fig:collision-rates-by-factual-ttc})
further highlight the potential of general-purpose
pretraining for automated driving.
Nevertheless, strong collision avoidance does not necessarily
translate into reliable route completion. As shown in
Tab.~\ref{tab:route-failure-breakdown}, generalist VLMs
can exhibit overly conservative driving behavior, potentially a consequence of their safety alignment training~\citep{safety_alignment}.
Our prompting experiments
(Tab.~\ref{tab:b2d_actor_cot} and
\ref{tab:sol62-prompt-comparison}) demonstrate that such
limitations can be partially mitigated through
natural-language instructions and explicit reasoning
about surrounding actors. This suggests that generalist
VLMs offer opportunities for flexible, language-based
control of driving behavior without additional training.

Despite these promising results, practical limitations
remain. As illustrated in
Figs.~\ref{fig:dev10-cost-vs-score} and
\ref{fig:dev10-latency-vs-score}, frontier VLMs incur substantial
inference costs and latency. Our evaluation addresses
these constraints by reducing the decision frequency to
4\,Hz. However, this setup does not establish the
feasibility of real-time deployment. Furthermore, our
experiments are conducted in CARLA, and the transferability
of these findings to more photorealistic environments,
such as AlpaSim~\citep{alpasim}, and real-world driving \mbox{remains unexplored.}

Another important direction for future research is to transfer
the generalization and reasoning capabilities of frontier
VLMs into smaller, more efficient driving models.
Alternatively, hybrid architectures could combine fast
specialist policies with generalist VLMs that provide
high-level guidance or intervene in challenging situations.
Further investigations into systematic prompt optimization,
counterfactual reasoning, and long-term memory may also
help improve the reliability and adaptability of
generalist VLMs in complex \mbox{driving environments}.

\newpage

%%%%%%%%%%%%%%%%%%%%%%%%%%%%%%%%%%%%%%%%%%%%%%%%%%%%%%%%%%%%%%%%%%%%%%%%%%%%%
\bibliography{main}
\bibliographystyle{tmlr}
\newpage

%%%%%%%%%%%%%%%%%%%%%%%%%%%%%%%%%%%%%%%%%%%%%%%%%%%%%%%%%%%%%%%%%%%%%%%%%%%%%
\appendix
\section{Appendix}

%%%%%%%%%%%%%%%%%%%%%%%%%%%%%%%%%%%%%%%%%%%%%%%%%%%%%%%%%%%%%%%%%%%%%%%%%%%%%
\subsection{Driving Prompt and Response Example
}\label{app:full_prompt}
% Must be 
We provide an example of the natural-language driving
interface using a planning request from a closed-loop
Bench2Drive rollout on \texttt{StaticCutIn}.
The prompt consists of a standard system prompt defining
the driving task and input-output interface, followed by
two optional components: guiding driving instructions
and actor-aware chain-of-thought reasoning.
The three system blocks are shown in the order sent,
with \texttt{actors} appearing first in the JSON output.
The example user message preserves the logged speed
history, navigation command, and speed limit alongside
three timestamped front-camera frames.
Lines beginning with \texttt{\#} label the prompt
components for the reader.
The complete logged GPT-6.2-Sol response follows.

% Add \usepackage{xcolor,framed,graphicx} to the paper preamble.
\begingroup
\newenvironment{drivingpromptpanel}[1]{%
  \def\FrameCommand{%
    \setlength{\fboxsep}{7pt}%
    \setlength{\fboxrule}{0.35pt}%
    \fcolorbox{black!22}{black!6}%
  }%
  \MakeFramed{\advance\hsize-\width\relax\FrameRestore}%
  \small\raggedright
  \setlength{\parskip}{3pt}%
  \noindent\textbf{#1}\par\smallskip
}{\endMakeFramed}
\newcommand{\drivingpromptlabel}[1]{%
  \par\smallskip
  \noindent\textcolor{black!75}{\texttt{\#}\enspace\emph{#1}}%
  \par\nopagebreak[4]%
}
\newcommand{\drivingpromptframe}[2]{%
  \begin{minipage}[t]{0.315\linewidth}%
  \centering\footnotesize
  Camera: FRONT\par
  \(\Delta t = #1\) s\par\smallskip
  \IfFileExists{#2}{%
    \includegraphics[width=\linewidth]{#2}%
  }{%
    \fcolorbox{black!22}{white}{%
      \parbox[c][10mm][c]{\dimexpr\linewidth-2\fboxsep-2\fboxrule\relax}{%
        \centering Image placeholder}}%
  }%
  \end{minipage}%
}

\begin{drivingpromptpanel}{1. Standard system prompt}
\drivingpromptlabel{Driving task and inputs}
You drive the ego vehicle from camera observations, current speed, road speed limit
and navigation.

\drivingpromptlabel{JSON output, target speed, and trajectory format}
Return only one JSON object with exactly actors, target\rule[-0.2ex]{0.45em}{0.4pt}speed, trajectory,
and rationale, in that order. Do not wrap it in Markdown or add text outside the
JSON. target\rule[-0.2ex]{0.45em}{0.4pt}speed is the desired longitudinal speed in metres per second;
use zero when stopping is necessary. trajectory is an ordered spatial path of
exactly twenty [x, y] points, approximately one metre apart starting about 2.4
metres along the planned path from the ego origin. Coordinates are in the CURRENT
ego frame: x forward, y right, in metres. The path describes road geometry
independently of target speed, including when stopped.

\drivingpromptlabel{Planning frequency and ego-frame trajectory coordinates}
The trajectory is a spatial path in the current ego vehicle coordinate frame, with
points approximately 1 metre apart. Points do not represent fixed time intervals.
Planning requests occur every 0.25 seconds of simulation time. Generate a
continuous, physically feasible path consistent with the observed roadway,
navigation instruction, and current vehicle pose.

The trajectory represents future positions of the ego vehicle actor origin, all
expressed in the coordinate frame fixed at the current observation. The x axis
follows the ego's current heading, which may differ from the lane direction. Setting
y to zero means continuing along that heading; it does not imply lane centring.
Infer the intended lane's centre and direction from the observed roadway. If the ego
is laterally displaced or misaligned, generate a smooth, physically feasible path
from its current pose that corrects both lateral position and heading, then follows
the lane centre.

\drivingpromptlabel{Controller lookahead and initial waypoint}
The controller uses a minimum steering lookahead of about 2.4~m. Begin the returned
points approximately 2.4~m along the planned path and continue at approximately 1~m
spacing along that path. Keep the coordinate origin at the current ego actor origin;
do not shift it to the first point. The connection from the current pose to the
first returned point must also be physically feasible.

\drivingpromptlabel{Camera observations and ego-speed history}
Each image is preceded by Camera: FRONT or Camera: REAR and a \(\Delta t\) value in
seconds relative to the current observation. Negative \(\Delta t\) denotes history;
zero \(\Delta t\) denotes the current observation. Images run from oldest to newest,
with FRONT before REAR at each timestamp. The separate Ego speed history block gives
measured speeds and the target speed active at each observation (the previous
accepted plan, or zero before the first plan), in metres per second over the last
two seconds, with \(\Delta t\) relative to the current observation. It runs oldest
to newest and includes only available samples, independently of camera history. An
unreached target speed alone does not justify reversing the prior driving decision.
Predict for the current observation in the CURRENT ego frame.

\drivingpromptlabel{Decision rationale}
rationale is a string: give one concise sentence summarizing the observable factors
behind your chosen speed and path. An empty string is accepted.

\drivingpromptlabel{Drivable area, lane keeping, and recovery}
Keep the vehicle and its planned trajectory on the drivable roadway; do not drive
off-road, onto sidewalks or pedestrian-only paths, or cut across curbs to reach a
waypoint.

During normal lane following, smoothly converge toward and track the lane centre,
aligning the vehicle's heading with the lane direction. Allow the transition needed
from the current pose, and retain the exceptions for turning, lane changes, and
collision avoidance.

If the ego vehicle leaves the drivable roadway or its intended lane, return smoothly
to the centre of the appropriate driving lane as soon as traffic and road geometry
permit. Choose a feasible recovery path that avoids collisions, curbs, and abrupt
steering.

\drivingpromptlabel{Speed selection and progress}
Drive to the route destination safely and efficiently while maintaining normal
traffic pace. Aim for the current speed limit whenever road geometry, traffic, and
right-of-way conditions permit. Match the prevailing speed of relevant traffic
travelling in the same direction, up to the speed limit, while maintaining a safe
following distance. When no reliable traffic-flow estimate is available, aim for the
speed limit subject to the observed driving conditions. Reduce speed as needed for
concrete conditions such as a slower lead vehicle, a sharp turn, a required stop or
yield, or a collision hazard; avoid unnecessarily low cruising speeds. After the
condition requiring slowing or stopping clears, accelerate promptly toward the
appropriate traffic-flow speed or speed limit.

\drivingpromptlabel{Traffic rules, right of way, and maneuver commitment}
Obey the road speed limit, traffic signals, required stops, and right-of-way rules.
Do not stop or wait unnecessarily.

At junctions, merges, and overtaking situations, when traffic rules and right of way
permit, the path is reasonably clear, and there is no immediate collision risk,
commit to the maneuver and continue through it smoothly.

Avoid indecision: once you begin a maneuver, continue it unless a new hazard or
traffic requirement requires you to stop or change course.

Resume normal progress promptly when the hazard clears or the required stop or yield
is complete.

\drivingpromptlabel{Camera calibration and coordinate conventions}
\textbf{Camera calibration:} Camera positions and trajectory coordinates are relative to the
current ego vehicle actor origin, not the camera origin. Axes are x forward, y
right, z up; positions are in metres. Camera rotations and horizontal field of view
are in degrees. Yaw zero faces forward; positive yaw turns toward the right. FRONT
is a single perspective camera. FRONT: position (x, y, z) = (-1.5, 0, 2) m; roll =
0, pitch = 0, yaw = 0 degrees; horizontal FOV = 110 degrees.

\drivingpromptlabel{Using camera history to estimate actor motion}
Use historical and current camera observations to estimate other actors' speeds and
intentions when planning the ego's next action.
\end{drivingpromptpanel}

\begin{drivingpromptpanel}{2. Guiding instructions}
Driving style and rules. These rules refine the guidance above for creeping,
junction progress and passing static obstacles.

\drivingpromptlabel{1. Creeping}
When you must yield or queue but the space directly ahead is free, do not hold
position far back: creep forward at 1.0-1.5 m/s. Speeds below 0.4 m/s are treated as
a stop by the controller, so a creep target must be at least 0.4 m/s; use 0 only
when you intend to stand still.

\begin{itemize}
  \setlength{\itemsep}{1pt}
  \setlength{\parsep}{0pt}
  \setlength{\topsep}{2pt}
  \item Behind a vehicle that is stopped or slow in traffic (for example queued at a
        junction or a light), close the gap to about 3-5 m before stopping, then
        follow it when it moves.
  \item Approaching a junction where you must yield, creep up to the stop line or
        the edge of the crossing area to get a clear view, then hold there. Do not
        creep into the path of crossing or oncoming traffic.
  \item At a stop sign, first come to a full stop; after that, creep forward to the
        edge of the crossing area for visibility.
\end{itemize}

\drivingpromptlabel{2. Junction progress}
Waiting at a junction is justified only by a specific conflicting road user, a red
light or a required stop. Name the road user you are yielding to; if you cannot name
one, proceed. A vehicle that is stopped, parked, or moving away from your path is
not a reason to wait. When the conflicting vehicle has passed and the next one is
not yet close, go: accelerate through the junction rather than creeping across it.

\drivingpromptlabel{3. Using the next lane around a static object}
A parked car, broken-down or crashed vehicle, construction zone or other stationary
object that blocks your lane will not move; waiting behind it does not resolve the
situation. Plan to pass it using the adjacent lane, including crossing the centre
line into the opposite-direction lane when necessary. Passing a static obstacle this
way is one of the lane-change and collision-avoidance exceptions to lane centring:
keep the trajectory in the adjacent lane until the ego has fully passed the
obstacle, then return to your lane.

\begin{itemize}
  \setlength{\itemsep}{1pt}
  \setlength{\parsep}{0pt}
  \setlength{\topsep}{2pt}
  \item Approach to about 5-8 m behind the obstacle and shift slightly left so you
        can see along the adjacent lane.
  \item Keep the trajectory as the full passing path (out into the adjacent lane,
        past the obstacle, back into your lane), even while target\rule[-0.2ex]{0.45em}{0.4pt}speed
        is 0.
  \item Go when the adjacent lane is clear for the whole pass: no vehicle in it
        between you and the end of the obstacle, and the nearest oncoming vehicle is
        still far enough away that you can pass and return before it arrives (as a
        guide, more than about 4 s away or beyond the far end of the obstacle by 30
        m or more). A vehicle in that lane that is stopped or moving away from you
        does not block the pass.
  \item Once you start the pass, complete it as soon as possible at up to the speed
        limit, especially when the borrowed lane carries oncoming traffic. Do not
        stop beside the obstacle.
\end{itemize}
\end{drivingpromptpanel}

\begin{drivingpromptpanel}{3. Actor-aware chain of thought}
\drivingpromptlabel{Actor list and driving output}
Road users. Before deciding, list the road users that matter for this decision in
actors, then give target\rule[-0.2ex]{0.45em}{0.4pt}speed, trajectory and rationale consistent with
that list.

\drivingpromptlabel{Actor eligibility and urgency order}
List vehicles, cyclists and pedestrians on the roadway that are moving or could
affect your path, including stopped vehicles in or blocking a lane. Do not list cars
parked in parking bays or along the curb outside your path, or cones, signs and
barriers. List at most five, most urgent first: the road user that could reach your
path soonest comes first. An empty list is allowed.

\drivingpromptlabel{Reported actor attributes}
\textbf{For each road user give:}

\begin{itemize}
  \setlength{\itemsep}{1pt}
  \setlength{\parsep}{0pt}
  \setlength{\topsep}{2pt}
  \item type: one of car, SUV, van, truck, bus, police car, ambulance, fire truck,
        pickup, motorcycle, bicycle, pedestrian, other.
  \item color: one of black, white, grey, red, blue, yellow, orange, green, unknown.
        Use the closest listed colour; grey includes silver. Use unknown when the
        colour cannot be judged (for example at night) and for pedestrians.
  \item x, y: the centre of the road user's visible box in the CURRENT FRONT image,
        normalised to 0-1 with the origin at the top-left corner, x to the right and
        y downwards, with two decimals.
  \item distance\rule[-0.2ex]{0.45em}{0.4pt}m: straight-line distance from the ego to the road user
        in metres.
  \item speed\rule[-0.2ex]{0.45em}{0.4pt}mps: the road user's speed in metres per second (magnitude;
        0 if stopped), estimated from the camera history.
\end{itemize}

\end{drivingpromptpanel}
\newpage
\begin{drivingpromptpanel}{Example user message}
\noindent\drivingpromptframe{-0.50}{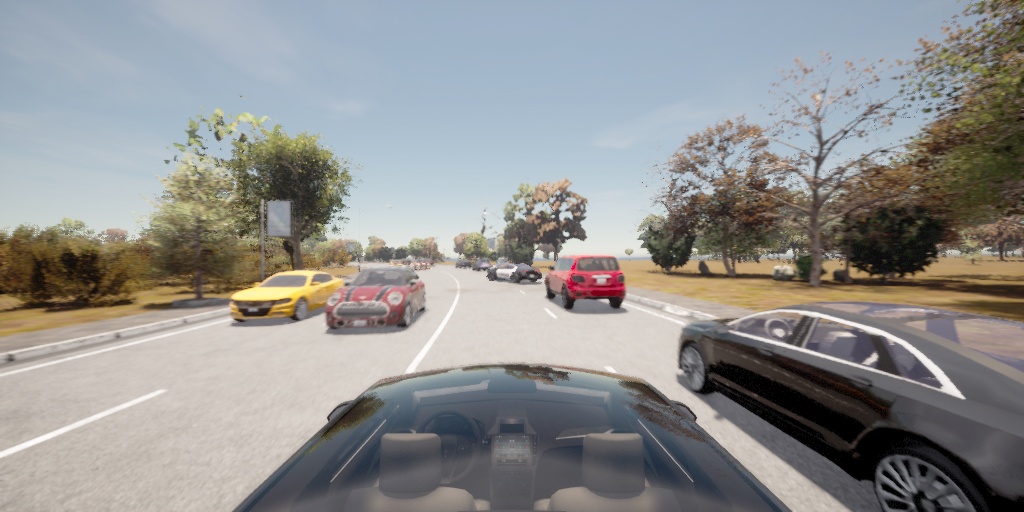}\hfill
\drivingpromptframe{-0.25}{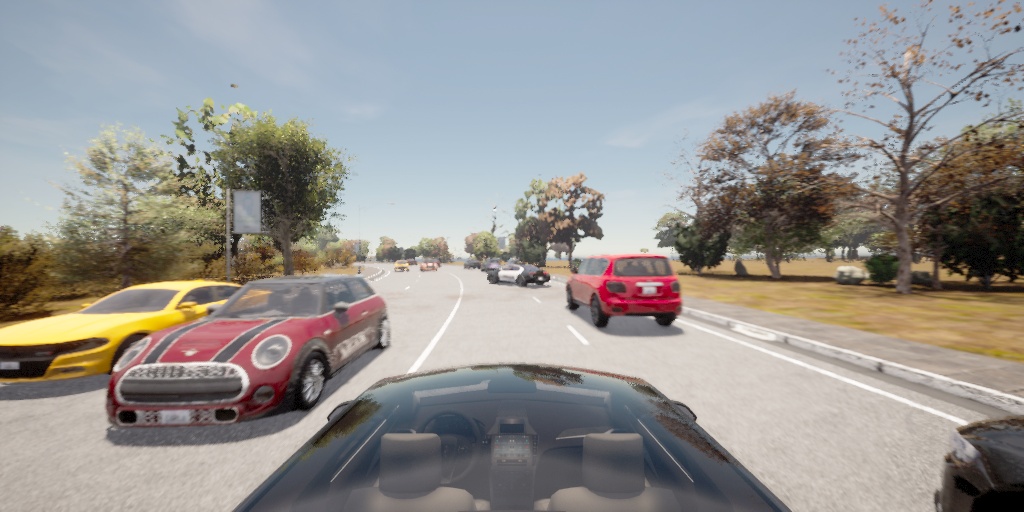}\hfill
\drivingpromptframe{0.00}{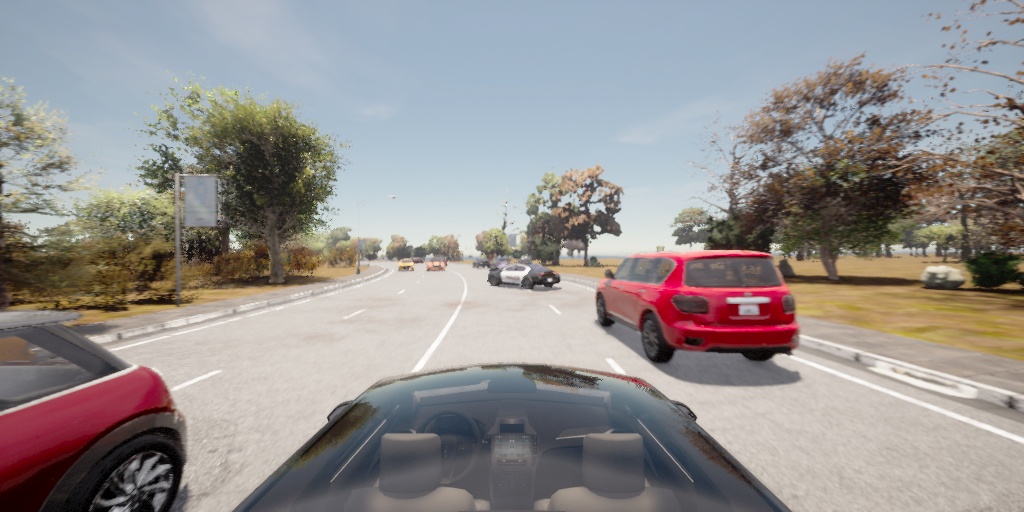}\par\smallskip
\textbf{Ego speed history:}\par
\begin{tabular}{@{}l@{}}
  \(\Delta t=-1.75\) s: 14.85 m/s; target: 13.89 m/s \\
  \(\Delta t=-1.50\) s: 14.41 m/s; target: 13.89 m/s \\
  \(\Delta t=-1.25\) s: 13.66 m/s; target: 13.89 m/s \\
  \(\Delta t=-1.00\) s: 13.37 m/s; target: 13.89 m/s \\
  \(\Delta t=-0.75\) s: 13.78 m/s; target: 13.89 m/s \\
  \(\Delta t=-0.50\) s: 13.75 m/s; target: 13.89 m/s \\
  \(\Delta t=-0.25\) s: 13.78 m/s; target: 13.89 m/s \\
  \(\Delta t=0.00\) s: 12.62 m/s; target: 8.50 m/s
\end{tabular}

Current speed: 12.6 m/s. Command: follow the road. Road speed limit: 13.89 m/s (50.0 km/h). What should the ego do next?
\end{drivingpromptpanel}

\begin{drivingpromptpanel}{Example model response}
\begingroup
\footnotesize\ttfamily
\setlength{\parskip}{0pt}
\newcommand{\drivingpromptjsonline}[2]{%
  \noindent\hangindent=#1em\relax\hangafter=1%
  \hspace*{#1em}#2\par
}
  \drivingpromptjsonline{0}{\{}
  \drivingpromptjsonline{1}{\textquotedbl{}actors\textquotedbl{}: [}
  \drivingpromptjsonline{2}{\{}
  \drivingpromptjsonline{3}{\textquotedbl{}type\textquotedbl{}: \textquotedbl{}police car\textquotedbl{}, \textquotedbl{}color\textquotedbl{}: \textquotedbl{}black\textquotedbl{},}
  \drivingpromptjsonline{3}{\textquotedbl{}x\textquotedbl{}: 0.51, \textquotedbl{}y\textquotedbl{}: 0.54,}
  \drivingpromptjsonline{3}{\textquotedbl{}distance\_m\textquotedbl{}: 24.0, \textquotedbl{}speed\_mps\textquotedbl{}: 0.0}
  \drivingpromptjsonline{2}{\},}
  \drivingpromptjsonline{2}{\{}
  \drivingpromptjsonline{3}{\textquotedbl{}type\textquotedbl{}: \textquotedbl{}SUV\textquotedbl{}, \textquotedbl{}color\textquotedbl{}: \textquotedbl{}red\textquotedbl{},}
  \drivingpromptjsonline{3}{\textquotedbl{}x\textquotedbl{}: 0.68, \textquotedbl{}y\textquotedbl{}: 0.6,}
  \drivingpromptjsonline{3}{\textquotedbl{}distance\_m\textquotedbl{}: 8.5, \textquotedbl{}speed\_mps\textquotedbl{}: 0.0}
  \drivingpromptjsonline{2}{\},}
  \drivingpromptjsonline{2}{\{}
  \drivingpromptjsonline{3}{\textquotedbl{}type\textquotedbl{}: \textquotedbl{}car\textquotedbl{}, \textquotedbl{}color\textquotedbl{}: \textquotedbl{}red\textquotedbl{},}
  \drivingpromptjsonline{3}{\textquotedbl{}x\textquotedbl{}: 0.09, \textquotedbl{}y\textquotedbl{}: 0.81,}
  \drivingpromptjsonline{3}{\textquotedbl{}distance\_m\textquotedbl{}: 3.7, \textquotedbl{}speed\_mps\textquotedbl{}: 13.0}
  \drivingpromptjsonline{2}{\},}
  \drivingpromptjsonline{2}{\{}
  \drivingpromptjsonline{3}{\textquotedbl{}type\textquotedbl{}: \textquotedbl{}car\textquotedbl{}, \textquotedbl{}color\textquotedbl{}: \textquotedbl{}red\textquotedbl{},}
  \drivingpromptjsonline{3}{\textquotedbl{}x\textquotedbl{}: 0.43, \textquotedbl{}y\textquotedbl{}: 0.52,}
  \drivingpromptjsonline{3}{\textquotedbl{}distance\_m\textquotedbl{}: 43.0, \textquotedbl{}speed\_mps\textquotedbl{}: 12.0}
  \drivingpromptjsonline{2}{\},}
  \drivingpromptjsonline{2}{\{}
  \drivingpromptjsonline{3}{\textquotedbl{}type\textquotedbl{}: \textquotedbl{}car\textquotedbl{}, \textquotedbl{}color\textquotedbl{}: \textquotedbl{}yellow\textquotedbl{},}
  \drivingpromptjsonline{3}{\textquotedbl{}x\textquotedbl{}: 0.4, \textquotedbl{}y\textquotedbl{}: 0.52,}
  \drivingpromptjsonline{3}{\textquotedbl{}distance\_m\textquotedbl{}: 46.0, \textquotedbl{}speed\_mps\textquotedbl{}: 12.0}
  \drivingpromptjsonline{2}{\}}
  \drivingpromptjsonline{1}{],}
  \drivingpromptjsonline{1}{\textquotedbl{}target\_speed\textquotedbl{}: 0.0,}
  \drivingpromptjsonline{1}{\textquotedbl{}trajectory\textquotedbl{}: [}
  \drivingpromptjsonline{2}{[2.4, -0.01], [3.4, -0.02],}
  \drivingpromptjsonline{2}{[4.4, -0.04], [5.4, -0.07],}
  \drivingpromptjsonline{2}{[6.4, -0.1], [7.4, -0.15],}
  \drivingpromptjsonline{2}{[8.4, -0.21], [9.4, -0.3],}
  \drivingpromptjsonline{2}{[10.39, -0.43], [11.38, -0.6],}
  \drivingpromptjsonline{2}{[12.36, -0.82], [13.33, -1.08],}
  \drivingpromptjsonline{2}{[14.28, -1.39], [15.22, -1.73],}
  \drivingpromptjsonline{2}{[16.15, -2.1], [17.07, -2.49],}
  \drivingpromptjsonline{2}{[18.0, -2.87], [18.93, -3.23],}
  \drivingpromptjsonline{2}{[19.87, -3.57], [20.82, -3.88]}
  \drivingpromptjsonline{1}{],}
  \drivingpromptjsonline{1}{\textquotedbl{}rationale\textquotedbl{}: \textquotedbl{}Brake before the angled police car and prepare to pass it on the left once the oncoming cars clear.\textquotedbl{}}
  \drivingpromptjsonline{0}{\}}
\endgroup
\end{drivingpromptpanel}

\endgroup

%%%%%%%%%%%%%%%%%%%%%%%%%%%%%%%%%%%%%%%%%%%%%%%%%%%%%%%%%%%%%%%%%%%%%%%%%%%%%
\subsection{Ablation Studies on Visual History and Reasoning Efforts}\label{app:setup_ablation}
\begin{figure*}[b]
  \centering
  \includegraphics[width=0.85\textwidth]{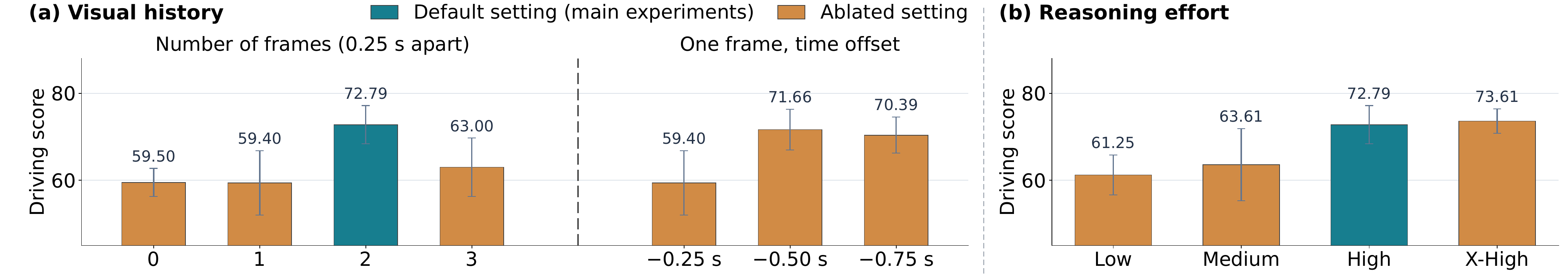}
  \caption{\textbf{Setup ablations for GPT~6.1-Sol on the Bench2Drive Dev10 subset} (10 routes; mean
    $\pm$ standard deviation of the driving score over three trials). Teal bars mark the default setting
    used in the main experiments (two history frames, high reasoning effort); orange bars mark ablated
    settings.
    \textbf{(a)}~Visual history: left, the number of past frames (spaced 0.25\,s apart); right, a single
    past frame taken 0.25, 0.50, or 0.75\,s before the current frame. 
    \textbf{(b)}~Reasoning effort: higher reasoning effort improves driving performance, with diminishing gains beyond the High setting.}
  \label{fig:ablation_setup}
\end{figure*}

We investigate the effects of visual history and reasoning
effort on the closed-loop driving performance of
\gptSixOneSol~using the Bench2Drive Dev10 subset.
As shown in Fig.~\ref{fig:ablation_setup}(a), providing
historical frames improves driving performance, with
two historical frames achieving the highest driving
score of 72.79, compared with 59.50 without history.
Adding a third historical frame reduces the score to
63.00, suggesting that excessive temporal information
may complicate the model's interpretation of the scene
rather than improve its driving decisions.
We further vary the temporal offset of a single
historical frame. Increasing the offset from 0.25\,s
to 0.50\,s improves the driving score from 59.40 to
71.66, while a further increase to 0.75\,s yields
a slightly lower score of 70.39.
These results suggest that temporal coverage, rather
than simply the number of historical frames, is
important for driving performance.

Fig.~\ref{fig:ablation_setup}(b) further shows that
increasing reasoning effort generally improves driving
performance, with diminishing gains at higher settings.
High reasoning effort achieves a driving score of 72.79,
close to the 73.61 obtained with X-High reasoning effort.
Based on these results, we adopt two historical frames
sampled at 0.25\,s intervals and high reasoning effort
as the default configuration for our main experiments.
\subsection{Benchmark Adaptations}\label{app:benchmark_adapt}
We adapted the ten-route Bench2Drive Dev10 subset from DriveTransformer~\citep{drive_transformer}.
We replaced route 25378 (\texttt{YieldToEmergencyVehicle}) with route 2847
(\texttt{OppositeVehicleRunningRedLight}) because the emergency vehicle
approaches from behind, outside the default front camera's field of view
when the ego vehicle needs to yield. The main B2D benchmark is unchanged.
In Fail2Drive, we shortened the time that obstacles block the road in the
\texttt{Wall} and \texttt{FullyBlocked} scenarios from 60 to 20 simulation seconds.
The obstacles then disappear, allowing the ego vehicle to wait and resume
driving within the 50-second route budget.
%%%%%%%%%%%%%%%%%%%%%%%%%%%%%%%%%%%%%%%%%%%%%%%%%%%%%%%%%%%%%%%%%%%%%%%%%%%%%

\subsection{Field-of-View Ablation}

We test whether surround vision helps in scenarios where the hazard comes from behind and, to this end, compare the standard \(110^\circ\) front camera with a \(360^\circ\) panorama setup on the five Bench2Drive \textit{YieldToEmergencyVehicle} routes. Each configuration runs three trials, for 30 routes in total. In these routes an emergency vehicle approaches from behind in the ego lane. The ego must move into an adjacent lane and let it pass before the scenario ends. 
\begin{wraptable}{r}{0.52\columnwidth}
  \vspace{-8pt}
  \centering
  \small
  \setlength{\tabcolsep}{3pt}
  \caption{
  \textbf{Effect of field of view on emergency-vehicle yielding.}
  Five Bench2Drive routes evaluated with \gptSixOneSol~
  (high reasoning, two history frames; mean $\pm$ std
  over three trials).
  }
  \label{tab:emergency_fov}
  \vspace{3pt}
  \begin{tabular}{@{}lccc@{}}
    \toprule
    \textbf{Field of View}
    & \textbf{DS} $\uparrow$
    & \textbf{SR} $\uparrow$
    & \makecell{\textbf{Emergency Vehicles}\\\textbf{Mentioned}} \\
    \midrule
    110$^\circ$ (front)
    & $70.0 \pm 0.0$ & $0.0$ & 0/15 \\
    360$^\circ$ (panorama)
    & $70.0 \pm 0.0$ & $0.0$ & 4/15 \\
    \bottomrule
  \end{tabular}
  \vspace{-8pt}
\end{wraptable}
Both configurations complete every route but fail to yield every time, giving a driving score of 70.0 and a success rate of 0\% (Tab.~\ref{tab:emergency_fov}). 
The 360$^\circ$ view does make the model aware of the emergency vehicle. Its rationale refers to the vehicle in 4 of 15 runs, against none with the front camera, and in two runs it explicitly plans to move right and yield. However, the model keeps waiting for a gap in the occupied adjacent lane, and the route ends before it changes lanes. In no run does the ego leave its lane, so the extra awareness never turns into a successful yield.

%%%%%%%%%%%%%%%%%%%%%%%%%%%%%%%%%%%%%%%%%%%%%%%%%%%%%%%%%%%%%%%%%%%%%%%%%%%%%
\subsection{Implementation Details of Observation Shifts}
\label{app:visual_robustness}
\label{app:visual-robustness}

We evaluated three changes to the visual observation on the ten Bench2Drive
Dev10 routes, using the original route weather and three trials per reported
setting. We varied the visual representation, camera configuration, and image
modality, using 110$^\circ$ front RGB (default) as the reference. API models
received the current observation and, when available, the observations from
$0.25$ and $0.50$\,s earlier. SimLingo used the current observation and its
original front-trained checkpoint for each condition in which it was evaluated.

\subsubsection{Camera intrinsics and extrinsics}
\label{app:robustness-camera-rigs}

Tab.~\ref{tab:robustness-camera-rigs} lists the camera extrinsics, image size,
and horizontal field of view (FOV) for each configuration. Mount positions and
orientations are relative to the CARLA ego-vehicle actor. The $x$-axis points
forward, $y$ points right, and $z$ points up. Positive yaw turns to the right.
Image sizes are reported as width by height.

\begin{table*}[t]
\centering
\small
\setlength{\tabcolsep}{4pt}
\caption{\textbf{Camera extrinsics and intrinsics for the Dev10 robustness evaluation.}
The fisheye row gives the output resolution and calibrated horizontal FOV.}
\label{tab:robustness-camera-rigs}
\resizebox{1\textwidth}{!}{
\begin{tabular}{@{}lcccc@{}}
\toprule
\textbf{Camera} & $\textbf{(x,y,z)}$ [m] & \textbf{(roll, pitch, yaw)} [$^\circ$] & \textbf{Resolution} & \textbf{Horizontal FOV} \\
\midrule
110$^\circ$ front RGB (default) & $(-1.50,0,2.00)$ & $(0,0,0)$ & $1024\times512$ & 110$^\circ$ \\
120$^\circ$ fisheye RGB & $(0.34,0.01,1.43)$ & $(0.15,-0.44,0.48)$ & $960\times540$ & 121.4$^\circ$ \\
\midrule
\multicolumn{5}{@{}l}{360$^\circ$ panorama RGB} \\
\quad Front-left & $(0,-0.30,2.25)$ & $(0,0,-57.50)$ & $384\times384$ & 60$^\circ$ \\
\quad Front & $(0.25,0,2.25)$ & $(0,0,0)$ & $384\times384$ & 60$^\circ$ \\
\quad Front-right & $(0,0.30,2.25)$ & $(0,0,57.50)$ & $384\times384$ & 60$^\circ$ \\
\quad Rear-right & $(-0.30,0.30,2.25)$ & $(0,0,122.50)$ & $384\times384$ & 60$^\circ$ \\
\quad Rear & $(-0.55,0,2.25)$ & $(0,0,180)$ & $384\times384$ & 60$^\circ$ \\
\quad Rear-left & $(-0.30,-0.30,2.25)$ & $(0,0,-122.50)$ & $384\times384$ & 60$^\circ$ \\
\bottomrule
\end{tabular}}
\end{table*}

\paragraph{110$^\circ$ front RGB (default).}
We adopt SimLingo's default camera configuration, which uses a single $1024\times512$
perspective RGB camera with a 110$^\circ$ horizontal FOV. It is mounted at
$(-1.5,0,2.0)$\,m relative to the ego actor, with zero roll, pitch, and yaw.

\paragraph{120$^\circ$ fisheye RGB.}
We use the PhysicalAI-AV~\citep{pav_dataset} front-wide camera calibration, which specifies a
121.4$^\circ$ horizontal and 67.3$^\circ$ vertical FOV. CARLA first renders a
$1920\times1080$ perspective image at the fisheye mount pose with a
135$^\circ$ horizontal FOV and lens distortion disabled. For each pixel in the
$960\times540$ output, OpenCV inverts the Kannala--Brandt fisheye model~\citep{fisheye} to
recover its viewing ray. The model uses $f_x=f_y=462.77$\,px, principal
point $(c_x,c_y)=(478.92,268.51)$\,px, and distortion coefficients
$(-0.04,\allowbreak 0.06,\allowbreak -0.07,\allowbreak 0.03)$.
We project each ray into the perspective source image with its pinhole
intrinsics and bilinearly sample the RGB values at the projected location.

\paragraph{360$^\circ$ panorama RGB.}
Six perspective cameras each capture a $384\times384$ image. At each
timestamp, we concatenate the front-left, front, and front-right panels in
that order to form the front strip, and the rear-right, rear, and rear-left
panels in that order to form the rear strip. The model receives both
$1152\times384$ strips, with panel boundaries preserved. In the calibration
ablation, we omit the API system prompt's camera calibration description,
including the panorama panel order.

\subsubsection{BEV semantics}
\label{app:robustness-semantic-bev}

\paragraph{Extent and content.}
We rasterize the CARLA vector map and simulator actor geometry into an
ego-aligned bird's-eye view (BEV). The canvas covers $x\in[0,48]$\,m longitudinally
and $y\in[-32,32]$\,m laterally. We multiply each span by $8$\,pixels/m and
round up to obtain a $512\times384$ image. Image up follows the ego heading,
and image right follows the ego's right side. The mapping from metres to pixel
coordinates is $(u,v)=(256+8y,\,384-8x)$, placing the ego origin on the bottom
boundary at $(256,384)$. The model receives this raster as its visual input at
each observation timestamp.

The map includes lanes, junctions, lane markings, sidewalks, crosswalks, and
stop lines. Traffic-light states color their mapped stop lines, and outlined
polygons mark stop-sign trigger areas. The renderer draws the ego vehicle,
other vehicles including parked vehicles, bicycles, pedestrians, traffic cones,
barriers, construction signs, and mapped obstacles such as guardrails using
class-colored footprints. A heading mark indicates the orientation of vehicles
and bicycles. Route guidance is supplied separately as text.

\paragraph{Visibility and occlusion.}
Two auxiliary CARLA cameras provide synchronized depth and instance
segmentation at the standard front RGB pose, resolution, and FOV. We discard
zero and far-plane depth samples and pixels labeled as sky or unclassified.
We back-project the remaining depth pixels to 3D and associate observations
with candidate objects using semantic labels, instance information, and
footprint and height consistency. For each object, ray intersections with its
footprint prism give the number of in-frame pixels it would cover without
occlusion. We draw an object when the number of matched pixels exceeds $30\%$
of that in-frame silhouette. An accepted object is drawn as its complete
footprint up to the canvas and FOV boundaries, including any occluded part of
that footprint.

We also include actors and mapped obstacles whose footprint lies within $2$\,m
of the ego footprint. Debris, poles, and generic mapped traffic signs
appear only through this proximity rule. The map and all non-ego footprints
are clipped to the horizontal $\pm55^\circ$ sector originating at the front
camera mount. Road-surface occlusion was disabled, so the mapped road and its annotations remain visible
throughout the sector, including behind occluders. The BEV semantics therefore combines
camera-based filtering with lane and map information. This resembles the scene representations used in classical automated driving systems.

\subsubsection{Front-camera image modalities}
\label{app:robustness-image-modalities}

Edge map and Depth map share the 110$^\circ$ front RGB (default) calibration
and $1024\times512$ image size. Each modality replaces the front RGB
observation sent to the model.
The dataset also retains the original RGB capture. API models receive a short
prompt description of the corresponding edge or depth encoding.

\paragraph{Edge map.}
We smooth each RGB channel independently with a $3\times3$ Gaussian kernel
and run Canny on each channel using low and high thresholds of $20$ and $60$
and the $L_2$ gradient magnitude. We take the pixelwise maximum of the three
binary edge maps, so a pixel is white if any channel detects an edge and
black otherwise. We copy this result into each of the three input channels.

\paragraph{Depth map.}
We mount a CARLA depth camera at the same position and orientation as the
front RGB camera and capture both images on the same simulator frame. For each
pixel, we decode the distance in metres from the three bytes that CARLA uses
to store it.

We use CARLA's logarithmic depth conversion to turn each distance into an
8-bit shade of gray. Nearby surfaces are dark, and the sky and the camera's
maximum depth of $1000$\,m appear white. We copy the same gray value into all
three RGB channels to give the model a grayscale depth image in the usual
RGB format.

\subsection{Avoidable Collisions} \label{app:avoidable_collision}
For each failed route with a collision, we analyze the first collision recorded
by the scorer. We consider a collision \emph{avoidable} when two conditions hold:
the struck actor was \emph{visible} to the model early enough to react, and an
available action, namely full braking, would still have \emph{prevented} the
collision. A collision is visible if the struck actor was identifiable in the
\(110^\circ\) front camera at least \(2\)\,s before impact. 
We check this by projecting the actor's ground-truth 3D bounding box into the
saved front-camera frames (one every \(0.25\)\,s) and having a human annotator
confirm the actor in at least one frame recorded at least \(2\)\,s before
impact. After a targeted review of the final pre-impact requests, we removed six
collisions in which the actor was absent from, or only marginally visible in,
the images of that request. A visible collision is \emph{avoidable} if braking
at the first decision at which the actor was confirmed visible would have
avoided it. We test this with the same rollout model as our collision analysis
(Sec.~\ref{sec:collision_avoidance}): starting from the logged ego state at that decision, the
ego follows the model's own predicted path at \(20\)\,Hz, using the agent's
lateral controller and a kinematic bicycle model, with full braking. The struck actor follows its
logged trajectory up to the factual impact and continues at its last
pre-impact velocity afterwards. The rollout runs for \(2\)\,s, past the factual impact time,
and counts a collision when the ego's footprint overlaps the struck actor's
footprint.

%%%%%%%%%%%%%%%%%%%%%%%%%%%%%%%%%%%%%%%%%%%%%%%%%%%%%%%%%%%%%%%%%%%%%%%%%%%%%
\subsection{Finishable and Non-Finishable Overtime}
\label{app:overtime-finishability}
To reduce evaluation costs, particularly given the high cost of API calls, we introduce an overtime infraction that terminates route execution. We apply the same termination criteria to both specialist and \mbox{generalist models}.
Each route is allocated a fixed budget of 1000 simulator ticks (50\,s at 20\,Hz). We distinguish between \textit{finishable} and \textit{non-finishable} routes based on whether route completion is feasible within the allocated budget under the prevailing traffic conditions. For instance, the ego vehicle may encounter a red light that remains red until the time budget is exhausted, making route completion infeasible regardless of the driving policy's ability. Under this criterion, we identify four cases for \gptSixTwoSol~and three cases for SimLingo as non-finishable within the allocated budget.

In addition to the fixed time budget, we employ a disagreement trigger to enable early termination when the evaluated policy exhibits a persistent failure to make progress, similar to the \textit{restart} triggers in RoG-DAgger and TakeVLA. Specifically, we run privileged experts (RoG-DAgger on B2D and PDM-Lite-F2D on F2D) in shadow mode within the same scene. Both experts achieve high driving scores on their respective benchmarks. The trigger is activated when, for 200 consecutive ticks (10\,s), both the ego vehicle's actual speed and the evaluated model's target speed remain below 0.1\,m/s, while the expert intends to proceed in at least half of these ticks, including the final tick. The expert is considered to intend to proceed when its target speed exceeds 1.5\,m/s and it is not required to stop due to a red light, a stop sign, a stationary vehicle, or an obstacle. Such persistent disagreement indicates that the ego vehicle remains stuck despite opportunities to proceed and that the evaluated policy fails to recover.

An overtime infraction is recorded whenever a route terminates due to either the exhaustion of its time budget or the activation of the disagreement trigger. Although overtime terminates route execution, it does not introduce an additional penalty to the driving score.

%%%%%%%%%%%%%%%%%%%%%%%%%%%%%%%%%%%%%%%%%%%%%%%%%%%%%%%%%%%%%%%%%%%%%%%%%%%%%
\subsection{Overtime Scenario Analysis}
Tab.~\ref{tab:sol_overtime_cases} categorizes the 65 overtime
routes of \gptSixTwoSol~that are feasible within the evaluation
budget. The most common failure occurs around static obstacles
(29 routes), where the model remains in its lane rather than
navigating around the obstruction. Another 13 routes time out
at junctions, where the model waits despite opportunities to
proceed. Together, these two categories account for 42 of
65 overtime routes (64.6\%). The remaining 23 routes involve
more diverse situations, including traffic-light delays,
vehicle queues, and routes without prolonged stops.
These results indicate that difficulties in navigating
obstacles and proceeding through junctions are major
contributors to \gptSixTwoSol's route completion failures.
\begin{table*}[t]
\centering
\small
\caption{\textbf{Overtime routes of \gptSixTwoSol~on Bench2Drive and Fail2Drive}, grouped by the situation in which the model stopped.
\emph{Static object}: the lane is blocked by a parked car, an obstacle or another static object, and the model stays in its lane instead of going around it.
\emph{Junction}: the model waits at a junction or stop sign while the expert would go.
\emph{Others}: long red lights that need a fast launch, other red-light waits, queues behind vehicles and routes where the model rarely stopped.
We exclude the 4 routes where the ego's traffic light never turned green, because no driver could finish them.
Numbers in brackets give the number of routes per scenario.}
\label{tab:sol_overtime_cases}
\vspace{4pt}
\begin{tabularx}{\textwidth}{@{}lrr>{\raggedright\arraybackslash\hyphenpenalty=10000\exhyphenpenalty=10000}X@{}}

\toprule
\textbf{Case} & \textbf{Routes} & \textbf{Avg.\ RC (\%)} & \textbf{Scenarios} \\
\midrule
Static object,\\ no go-around & 29 & 40.0 &
Accident (3), AccidentTwoWays (3), ConstructionObstacle, ConstructionObstacleTwoWays (4), HazardAtSideLane (2), ParkedObstacle, ParkedObstacleTwoWays (2), ParkingExit, Base\_BadParking (3), Base\_ConstructionPermutations (2), Base\_CustomObstacles (5), Base\_PedestrianCrowd, Generalization\_CustomObstacles \\
\addlinespace
Junction & 13 & 43.5 &
NonSignalizedJunctionLeftTurn (4), NonSignalizedJunctionRightTurn (4), OppositeVehicleRunningRedLight, SignalizedJunctionLeftTurn, SignalizedJunctionLeftTurnEnterFlow, Base\_Animals, Generalization\_Animals \\
\addlinespace
Others & 23 & 50.8 &
EnterActorFlow (4), VanillaSignalizedTurnEncounterRedLight (2), VehicleTurningRoutePedestrian (2), BlockedIntersection, NonSignalizedJunctionLeftTurn, PedestrianCrossing, T\_Junction, CrossingBicycleFlow, AccidentTwoWays, HardBreakRoute, ConstructionObstacleTwoWays, HazardAtSideLaneTwoWays, SignalizedJunctionLeftTurn, Base\_HardBrake, Generalization\_ConstructionPermutations, Generalization\_CustomObstacles, Generalization\_PedestriansOnRoad, Generalization\_PedestrianCrowd \\
\midrule
Total & 65 & 44.5 & \\
\bottomrule
\end{tabularx}
\end{table*}
\subsection{Detailed Results on B2D and F2D}
Tab.~\ref{tab:b2d-multi-ability} provides a breakdown of
driving abilities, efficiency, and comfort on Bench2Drive.
Generalist VLMs achieve competitive multi-ability scores,
with \gptSixTwoAstra~and \gptSixTwoSol~approaching SimLingo's
mean score of 57.37\%.
Notably, \gptSixTwoSol~achieves the highest emergency
braking score (78.33\%), exceeding SimLingo by 10 percentage
points. However, generalist VLMs generally achieve lower
efficiency scores, indicating that generalist VLMs drive slower than specialist SimLingo.

Tab.~\ref{tab:f2d-scenario-classes} further breaks down
performance across the four Fail2Drive scenario classes.
While SimLingo remains competitive on Base scenarios,
generalist VLMs show clear advantages on Generalization
scenarios, particularly in visual-lateral, behavior,
and robustness categories.
For example, \gptSixTwoSol~achieves 75.95 in behavior
generalization, compared with SimLingo's 24.01.
These results suggest that generalist VLMs are better
able to maintain driving performance under the evaluated
scenario variations.
\begin{table*}[t]
\centering
\small
\caption{\textbf{Bench2Drive multi-ability, efficiency, and comfort scores} (\%) on
220 routes. Mean is the arithmetic average of the five ability scores; higher is better in every column.}
\label{tab:b2d-multi-ability}
\vspace{4pt}
\resizebox{1\linewidth}{!}{
\begin{tabular}{@{}lrrrrr>{\columncolor{gray!15}}rrr@{}}
\toprule
\textbf{Model} & \textbf{Overtaking} & \textbf{Merging} & \textbf{\makecell{Emergency\\braking}} & \textbf{Give way}
& \textbf{\makecell{Traffic\\signs}} & \cellcolor{white} \textbf{Mean} & \textbf{Efficiency} & \textbf{Comfort} \\
\midrule
\addlinespace[3pt]
\multicolumn{9}{l}{\textit{Specialist driving models}} \\[2pt]
SimLingo & \textbf{57.78} & 41.25 & 68.33 & \textbf{50.00}
                        & \textbf{69.47} & \textbf{57.37} & \textbf{251.17} & 29.29 \\
\midrule
\addlinespace[3pt]
\multicolumn{9}{l}{\textit{Generalist VLM models}} \\[2pt]
\gptSixAstra~           & 53.33 & 43.75 & 60.00 & \textbf{50.00}
                        & 54.21 & 52.26 & 217.01 & 32.02 \\
\gptSixOneSol~           & 44.44 & 43.75 & 56.67 & \textbf{50.00}
                        & 60.00 & 50.97 & 219.27 & 30.22 \\
\gptSixOneTerra          & 17.78 & 27.50 & 38.33 & 40.00
                        & 28.42 & 30.41 & 192.93 & \textbf{40.14} \\
\gptSixTwoAstra         & \textbf{57.78} & \textbf{51.25} & 58.33 & \textbf{50.00}
                        & 63.68 & 56.21 & 225.92 & 29.83 \\
\gptSixTwoSol~           & 48.89 & 37.50 & \textbf{78.33} & \textbf{50.00}
                        & 65.79 & 56.10 & 206.06 & 30.37 \\
\fableFiveTwo       & 51.11 & 37.50 & 61.67 & \textbf{50.00}
                        & 60.53 & 52.16 & 232.53 & 24.15 \\
\bottomrule
\end{tabular}}
\end{table*}
\begin{table*}[t]
\centering
\small
\caption{\textbf{Fail2Drive scenario-class scores} on 100 Base and 100 Generalization
routes. Each score is the harmonic mean of the class driving score and success
rate. Gen denotes Generalization. Generalist VLMs maintain stronger performance across
generalization scenarios, particularly in behavior and
robustness, where SimLingo exhibits substantial degradation.}
\label{tab:f2d-scenario-classes}
\vspace{4pt}
\begin{tabular}{@{}lrrrrrrrr@{}}
\toprule
\multirow{2}{*}{\textbf{Model}}
& \multicolumn{2}{c}{\textbf{Visual-lon}}
& \multicolumn{2}{c}{\textbf{Visual-lat}}
& \multicolumn{2}{c}{\textbf{Behavior}}
& \multicolumn{2}{c}{\textbf{Robustness}} \\
\cmidrule(lr){2-3}\cmidrule(lr){4-5}\cmidrule(lr){6-7}\cmidrule(lr){8-9}
& Base & Gen & Base & Gen & Base & Gen & Base & Gen \\
\midrule
\addlinespace[3pt]
\multicolumn{9}{l}{\textit{Specialist driving models}} \\[2pt]
SimLingo  & \textbf{76.10} & 67.36 & \textbf{69.20} & 49.60
                        & 80.47 & 24.01 & 91.54 & 69.50 \\
\midrule
\addlinespace[3pt]
\multicolumn{9}{l}{\textit{Generalist VLM models}} \\[2pt]
\gptSixAstra            & 68.31 & 60.05 & 24.36 & 56.47 & 82.56 & 63.18 & 88.72 & 88.14 \\
\gptSixOneSol            & 70.85 & 68.67 & 44.47 & 53.38 & 83.74 & 59.94 & 93.82 & 88.27 \\
\gptSixOneTerra         & 62.19 & 41.58 &  7.30 & 33.88 & 77.89 & 64.38 & 82.35 & 83.49 \\
\gptSixTwoAstra          & 73.58 & \textbf{71.15} & 54.09 & \textbf{79.68}
                        & \textbf{98.27} & 67.77 & 93.71 & \textbf{93.69} \\
\gptSixTwoSol            & 68.18 & 69.12 & 63.39 & 70.63
                        & 91.23 & \textbf{75.95} & \textbf{93.88} & 93.67 \\
\bottomrule
\end{tabular}
\end{table*}
%%%%%%%%%%%%%%%%%%%%%%%%%%%%%%%%%%%%%%%%%%%%%%%%%%%%%%%%%%%%%%%%%%%%%%%%%%%%%
\subsection{Inference Latency and Cost}

\begin{figure}[t]
    \centering
    \includegraphics[
        width=\linewidth,
        trim=0 0 0 65bp,
        clip
    ]{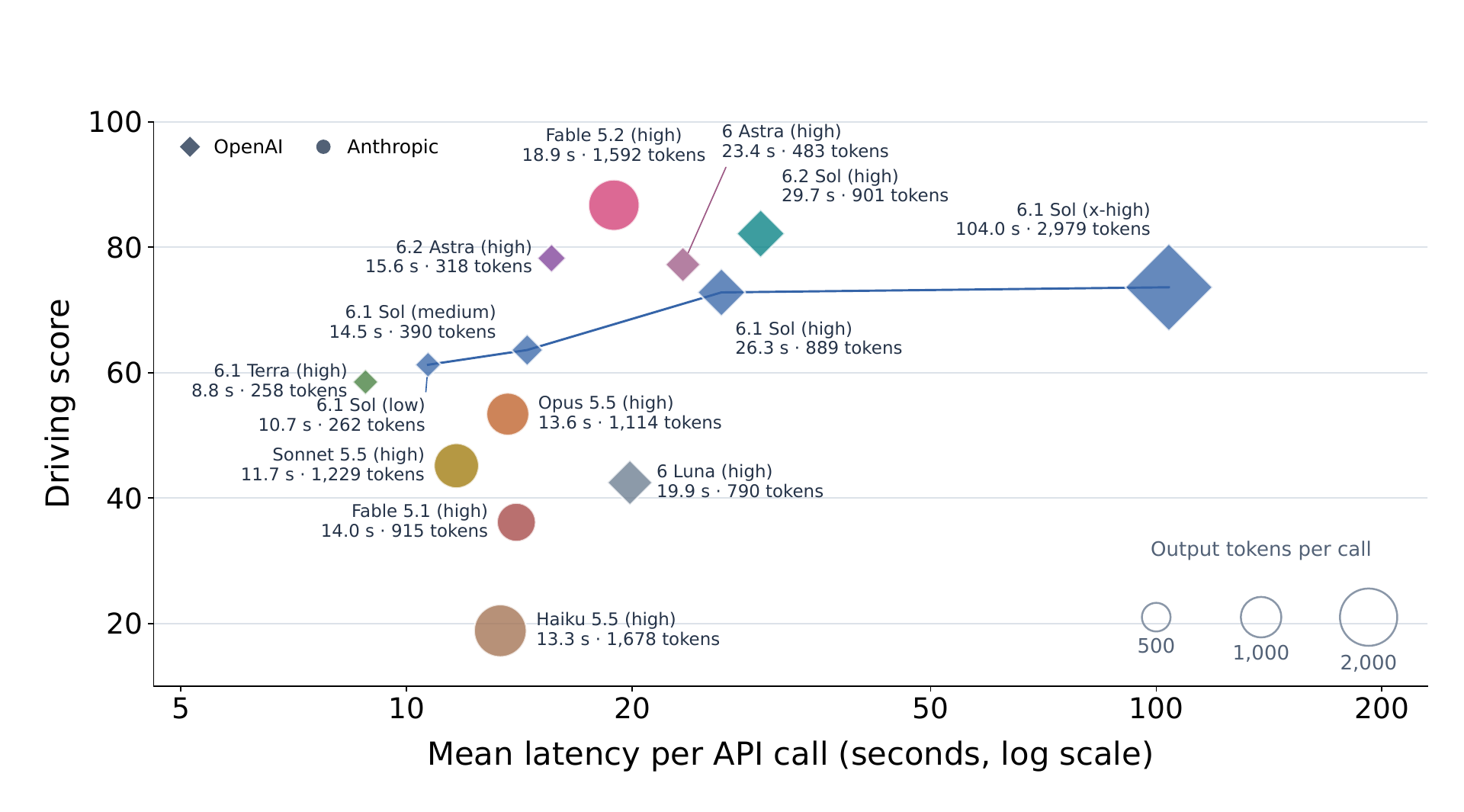}
    \caption{
        \textbf{Driving score versus API latency on Dev10.}
        Each point represents a model configuration, averaged over
        three trials. Latency is measured per successful API call
        (log scale). CARLA simulation time is excluded. Marker area indicates mean output tokens
        per call.
    }
    \label{fig:dev10-latency-vs-score}
\end{figure}

\begin{figure}[t]
    \centering
    \includegraphics[
        width=\linewidth,
        trim=0 0 0 65bp,
        clip
    ]{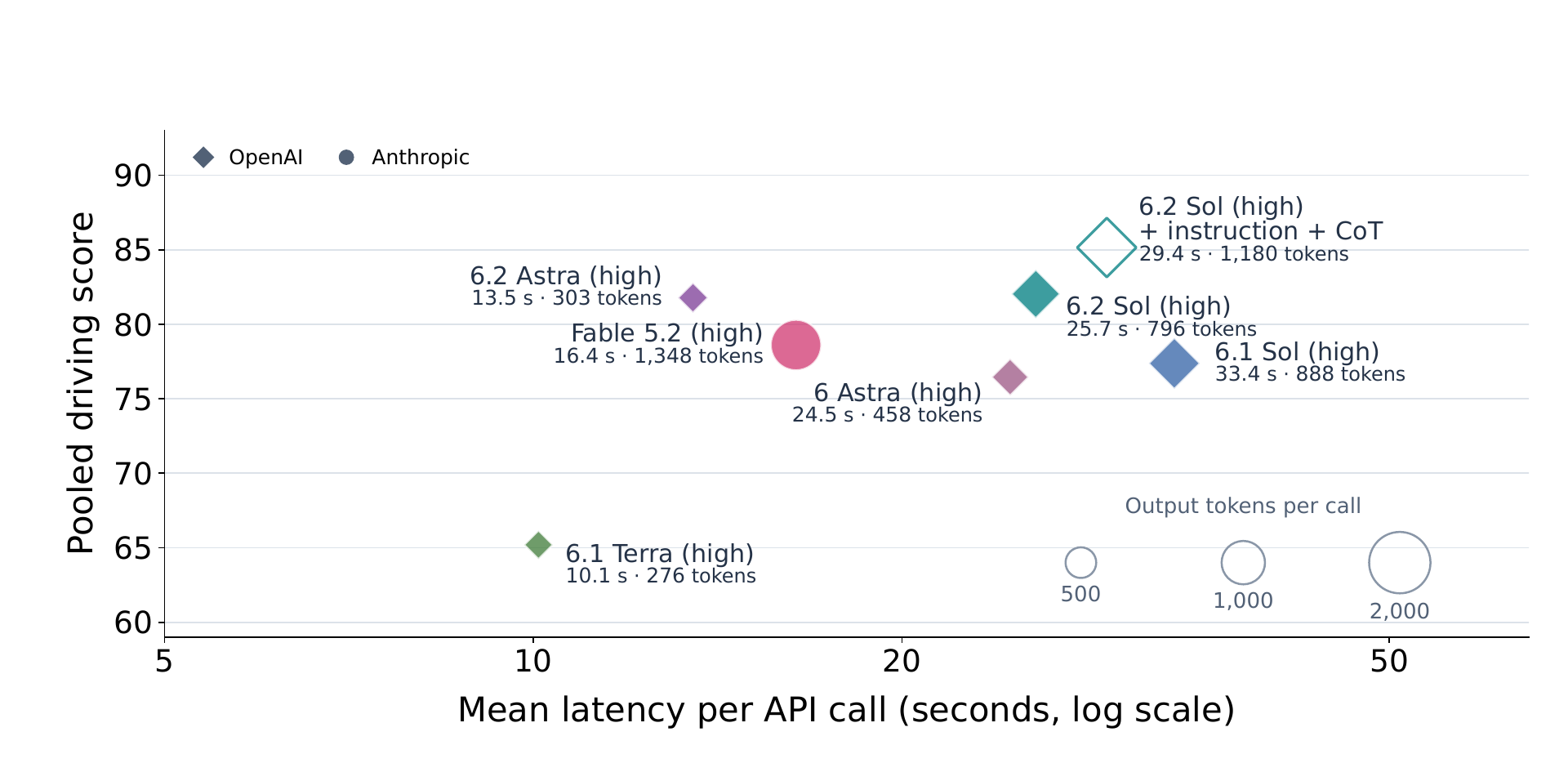}
    \caption{
        \textbf{Driving score versus API latency on
        Bench2Drive and Fail2Drive.}
        Driving scores are pooled across both benchmarks.
        Latency is measured per API call (log scale). CARLA simulation time is excluded. 
        Marker area indicates mean output tokens per call.
        ``Instruction + CoT'' denotes the combination of our
explicit driving instructions and actor-aware chain-of-thought reasoning.
    }
    \label{fig:b2d-f2d-latency-vs-score}
\end{figure}

Figures~\ref{fig:dev10-latency-vs-score} and
\ref{fig:b2d-f2d-latency-vs-score} illustrate the
relationship between driving performance and inference
latency on Dev10 and the full Bench2Drive and Fail2Drive
benchmarks, respectively.
The results reveal that frontier VLMs incur substantial
inference latency, making their current deployment
impractical for real-time driving.
For example, \gptSixTwoSol~requires an average of
29.7\,s per call on Dev10 and 25.7\,s on the full
benchmarks, far exceeding the 0.25\,s decision interval
used in our closed-loop evaluation.
Increasing reasoning effort further exacerbates this
limitation. For \gptSixOneSol, increasing reasoning
effort from High to X-High improves the Dev10 driving
score only marginally, from 72.8 to 73.6, while
increasing mean output length from 889 to 2,979 tokens
and latency from 26.3 to 104.0\,s per call.
These results highlight the substantial gap between
the demonstrated driving capabilities of frontier VLMs
and the inference efficiency required for practical
real-time deployment.

\begin{figure}[t]
    \centering
    \includegraphics[
        width=\linewidth,
        trim=0 0 0 65bp,
        clip
    ]{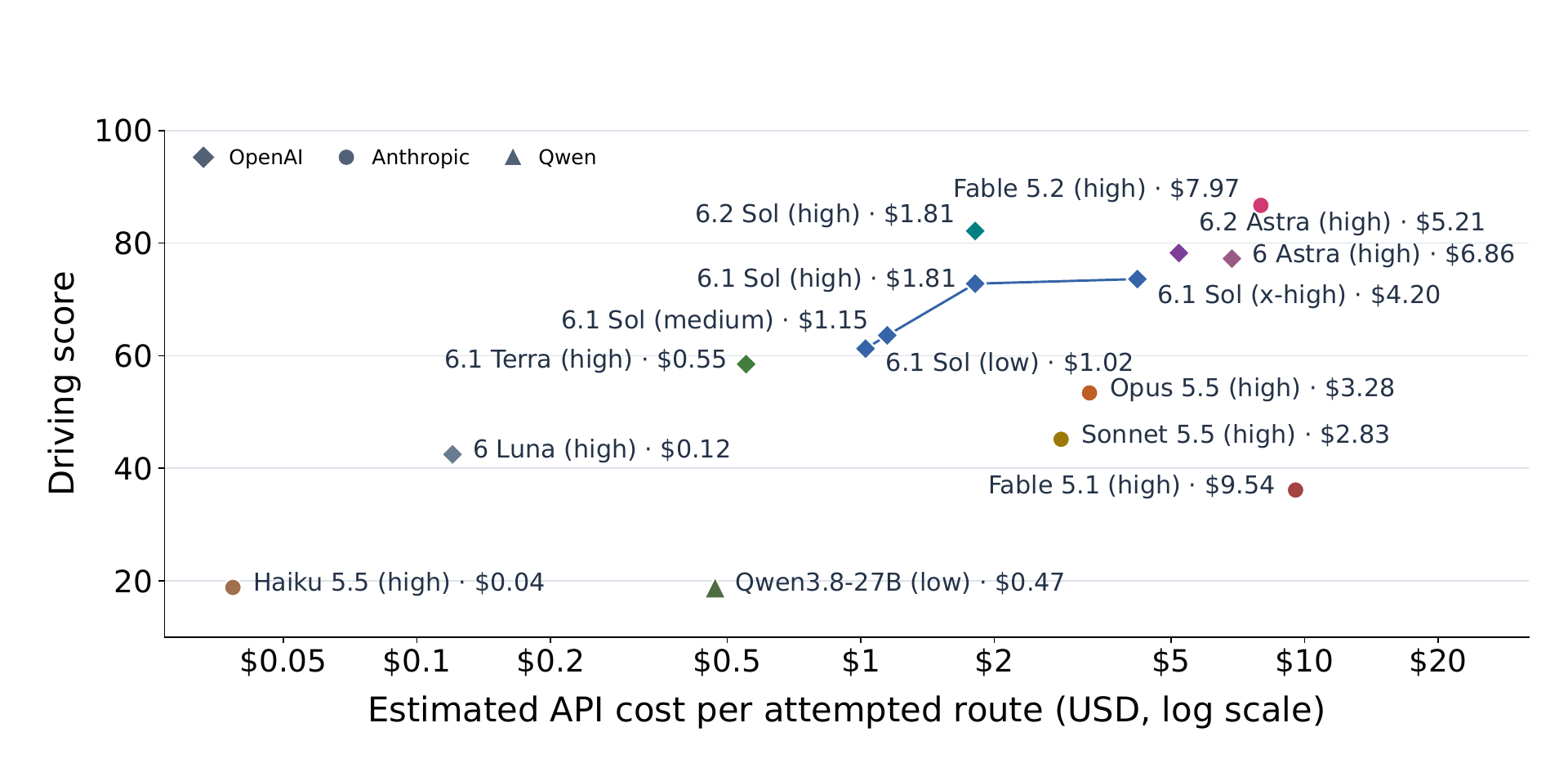}
    \caption{
        \textbf{Driving score versus estimated API cost on Dev10.}
        Each point represents a model configuration, averaged over
        three trials. Cost is estimated per attempted route
        (USD, log scale).
    }
    \label{fig:dev10-cost-vs-score}
\end{figure}

\begin{figure}[t]
    \centering
    \includegraphics[
        width=\linewidth,
        trim=0 0 0 65bp,
        clip
    ]{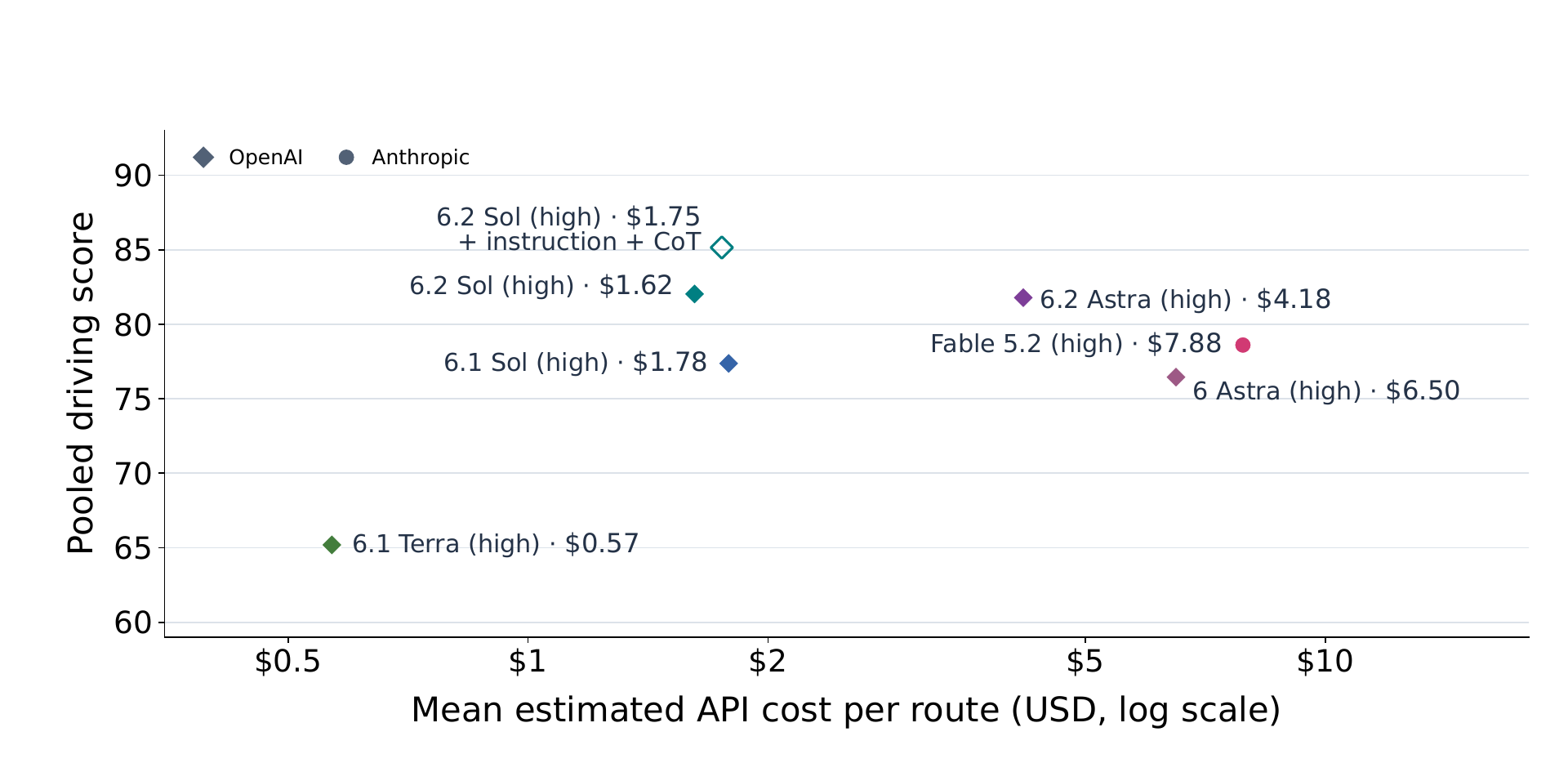}
    \caption{
        \textbf{Driving score versus estimated API cost on
        Bench2Drive and Fail2Drive.}
        Driving scores are pooled across both benchmarks.
        Cost is estimated per route (USD, log scale).
        ``Instruction + CoT'' denotes the combination of our
explicit driving instructions and actor-aware chain-of-thought reasoning.
    }
    \label{fig:b2d-f2d-cost-vs-score}
\end{figure}

Separately, Figures~\ref{fig:dev10-cost-vs-score} and
\ref{fig:b2d-f2d-cost-vs-score} compare driving
performance with estimated API costs.
On Dev10, \fableFiveTwo~achieves the highest mean
driving score of 86.7 at an estimated cost of
\$7.97 per attempted route, whereas \gptSixTwoSol~
achieves 82.2 at a substantially lower cost of
\$1.81.
A similar pattern emerges on the full benchmarks,
where \gptSixTwoSol~achieves competitive driving
performance at an estimated cost of \$1.62 per route,
compared with \$4.18 for \gptSixTwoAstra~and
\$7.88 for \fableFiveTwo.
Furthermore, adding driving instructions and actor-aware
CoT improves the pooled driving score while increasing
the estimated cost only modestly, from \$1.62 to
\$1.75 per route.
These results highlight the favorable trade-off
between driving performance and inference cost
offered by \gptSixTwoSol, despite the substantial
latency limitations shared by frontier VLMs.

% Dev10: Latency

% Full benchmarks: Latency

% Dev10: Cost

% Full benchmarks: Cost
\end{document}